%% file: main.tex
\documentclass[numbers]{mhug}   % options: a4, numbers

\usepackage{setspace}
\input{preamble}

\title{Zero-Shot Brain-to-Image Retrieval}

\author[1]{Ester Riccardi}
\author[1]{Benedetta Liberatori}
\author[2]{Nicola Dall'Asen}
\author[1]{Alix Lamouroux}
\author[1]{Roberto Bottini}
\author[1]{Paolo Rota}

\affiliation[1]{University of Trento}
\affiliation[2]{SB Intuitions}

\abstract{%
Brain-to-image decoding seeks to reconstruct or retrieve visual stimuli from neural activity, providing insight into how the brain encodes visual information and enabling advances in brain-computer interfaces.
Most existing brain-to-image retrieval methods either train a separate model for each subject or train across subjects before fine-tuning on new individuals, which limits scalability.
Few-shot methods relax this constraint, reducing the amount of data needed, but still rely on samples from each unseen subject.
While recent zero-shot approaches primarily target image reconstruction, zero-shot retrieval remains challenging, with prior work requiring large-scale training data to generalize across subjects.
We tackle zero-shot brain-to-image retrieval on new, unseen subjects, for which no stimulus-fMRI response pairs are required, and we present Brain-to-Image Retrieval through Distillation (\ourmethod).
Our approach uses functional localizer (fLoc) maps as privileged information available only during training.
These maps identify category-selective regions in the visual cortex, providing information about its functional organization.
Knowledge is distilled from a teacher that receives these maps into a student that sees only fMRI responses, requiring neither fLoc nor subject-specific adaptation at inference.
\ourmethod achieves state-of-the-art zero-shot retrieval both in-domain and out-of-domain.
It also surpasses few-shot methods, even when using less data than they require.
}

\date{\today}
\metadata[Contact]{\email{ester.riccardi@unitn.it}}
\metadata[Code]{\url{https://github.com/e-ricc/BIRD}}
\metadata[Website]{\url{https://e-ricc.github.io/BIRD}}
\begin{document}
\maketitle

\input{sec/1_intro}
\input{sec/2_related}
\input{sec/3_method}
\input{sec/4_exp}
\input{sec/5_ablations}
\input{sec/6_conclusion}

\paragraph{Acknowledgements.} We acknowledge EuroHPC Joint Undertaking for awarding us access to MareNostrum at BSC, Spain, and Leonardo at CINECA, Italy. We also thank the Deep Learning Lab of the ProM Facility for the GPU time.

\bibliographystyle{plainnat}
\bibliography{references}

% ------------------------------------------------------------- appendix
\beginappendix
\input{sec/X_suppl}

\end{document}

%% file: preamble.tex
\usepackage[table]{xcolor}
\usepackage{nicematrix}
\usepackage{wrapfig}
\usepackage[bottom]{footmisc}

\usepackage[hyperpageref]{backref}
\usepackage[hyperpageref]{backref}
\renewcommand*{\backrefalt}[4]{\ifcase #1 \or {\footnotesize #2}\else {\footnotesize #2}\fi}

\crefname{appendix}{Appendix}{Appendices}
\Crefname{appendix}{Appendix}{Appendices}
\crefname{subappendix}{Appendix}{Appendices}
\Crefname{subappendix}{Appendix}{Appendices}

\ExplSyntaxOn
\bool_if_exist:NT \l__nicematrix_color_inside_bool
  {
    \bool_set_true:N \l__nicematrix_color_inside_bool
    \bool_if_exist:NT \l__nicematrix_code_before_bool
      { \bool_set_true:N \l__nicematrix_code_before_bool }
  }
\ExplSyntaxOff

\definecolor{baselinecol}{RGB}{238,119,51}
\definecolor{methodcol}{RGB}{34,136,51}
\definecolor{braincodec}{RGB}{238,51,119}
\definecolor{zebra}{RGB}{139,90,43}
\definecolor{teachercol}{RGB}{51,34,136}
\definecolor{studentcol}{RGB}{238,119,51}

\newcommand{\rowcolormethod}{\rowcolor{methodcol!30}}
\newcommand{\hlbox}[2]{{\setlength{\fboxsep}{1.5pt}\colorbox{#1!30}{\vphantom{Ay}#2}}}
\newcommand{\prompt}[1]{{\fontfamily{lmtt}\selectfont\bfseries #1}}

\newcolumntype{M}{w{c}{2cm}}
\newcommand{\tablesetup}{\scriptsize\setlength{\tabcolsep}{2pt}}
\newcommand{\ms}[2]{%
  \makebox[2.1em][r]{#1}%
  \makebox[0.65em][c]{\scalebox{0.8}{$\pm$}}%
  \makebox[1.2em][l]{\scalebox{0.8}{$#2$}}%
}

\newcommand{\ourmethod}{BIRD\xspace}
\newcommand{\baseline}{BrainDINOv3\xspace}
\newcommand{\imgencoder}{\mathcal{E}_I\xspace}
\newcommand{\brainencoder}{\mathcal{E}_B\xspace}
\newcommand{\brainencoderfloc}{\brainencoder^{*}\xspace}
\newcommand{\teacher}{t}
\newcommand{\student}{s}
\def\suppmat{\textit{Supp. Mat.}}

\newcounter{tabpart}[table]

\newcommand{\tablepartlabel}[1]{\refstepcounter{tabpart}\label{#1}}

\makeatletter
\newcommand{\captionanchorhere}{\caption@start@}
\makeatother

\definecolor{grad0}{RGB}{90,130,230}
\definecolor{grad1}{RGB}{230,95,35}
\definecolor{grad2}{RGB}{200,40,110}
\definecolor{grad3}{RGB}{200,135,0}
\definecolor{grad4}{RGB}{110,80,210}
\ExplSyntaxOn
\int_new:N \l__grad_i_int
\int_new:N \l__grad_n_int
\int_new:N \l__grad_seg_int
\fp_new:N \l__grad_t_fp
\seq_new:N \l__grad_words_seq
\cs_new_protected:Npn \__grad_char:n #1
 {
  \fp_set:Nn \l__grad_t_fp { 4 * \l__grad_i_int / max(\l__grad_n_int - 1, 1) }
  \int_set:Nn \l__grad_seg_int { \fp_eval:n { min(floor(\l__grad_t_fp), 3) } }
  \textcolor{grad\int_use:N \l__grad_seg_int
    !\fp_eval:n { round(100 * (1 - (\l__grad_t_fp - \l__grad_seg_int)), 0) }
    !grad\int_eval:n { \l__grad_seg_int + 1 }}{\textbf{#1}}
  \int_incr:N \l__grad_i_int
 }
\NewDocumentCommand{\gradtext}{m}
 {
  \seq_set_split:Nnn \l__grad_words_seq { ~ } {#1}
  \int_zero:N \l__grad_n_int
  \seq_map_inline:Nn \l__grad_words_seq
   { \int_add:Nn \l__grad_n_int { \str_count:n {##1} } }
  \int_zero:N \l__grad_i_int
  \seq_map_indexed_inline:Nn \l__grad_words_seq
   {
    \int_compare:nNnT {##1} > {1} { \c_space_tl }
    \str_map_inline:nn {##2} { \__grad_char:n {####1} }
   }
 }
\ExplSyntaxOff

\makeatletter
\newsavebox\tbl@box
\def\tablescale{1}
\newcommand{\reftable}[1]{%
  \sbox\tbl@box{#1}%
  \xdef\tablescale{\strip@pt\dimexpr\numexpr 65536*\dimexpr\textwidth\relax/\wd\tbl@box\relax sp\relax}%
  \immediate\write\@auxout{\gdef\string\tablescale{\tablescale}}%
  \scalebox{\tablescale}{\usebox\tbl@box}}
\newcommand{\fittable}[1]{%
  \sbox\tbl@box{#1}%
  \ifdim\tablescale\wd\tbl@box>\linewidth
    \resizebox{\linewidth}{!}{\usebox\tbl@box}%
  \else
    \scalebox{\tablescale}{\usebox\tbl@box}%
  \fi}
\newlength\tbl@target
\newcommand{\fullfittable}[2]{%
  \setlength\tbl@target{\dimexpr\numexpr 65536*\dimexpr\linewidth\relax/\numexpr\dimexpr\tablescale pt\relax\relax\relax sp\relax}%
  \sbox\tbl@box{#2}%
  \ifdim\wd\tbl@box<\tbl@target
    \setlength\tabcolsep{\dimexpr\tabcolsep+(\tbl@target-\wd\tbl@box)/\numexpr 2*#1\relax\relax}%
    \sbox\tbl@box{#2}%
  \fi
  \fittable{\usebox\tbl@box}}
\makeatother

%% file: sec/1_intro.tex
\section{Introduction}
\label{sec:intro}

\begin{figure}[t]
    \centering
    \includegraphics[width=0.7\linewidth]{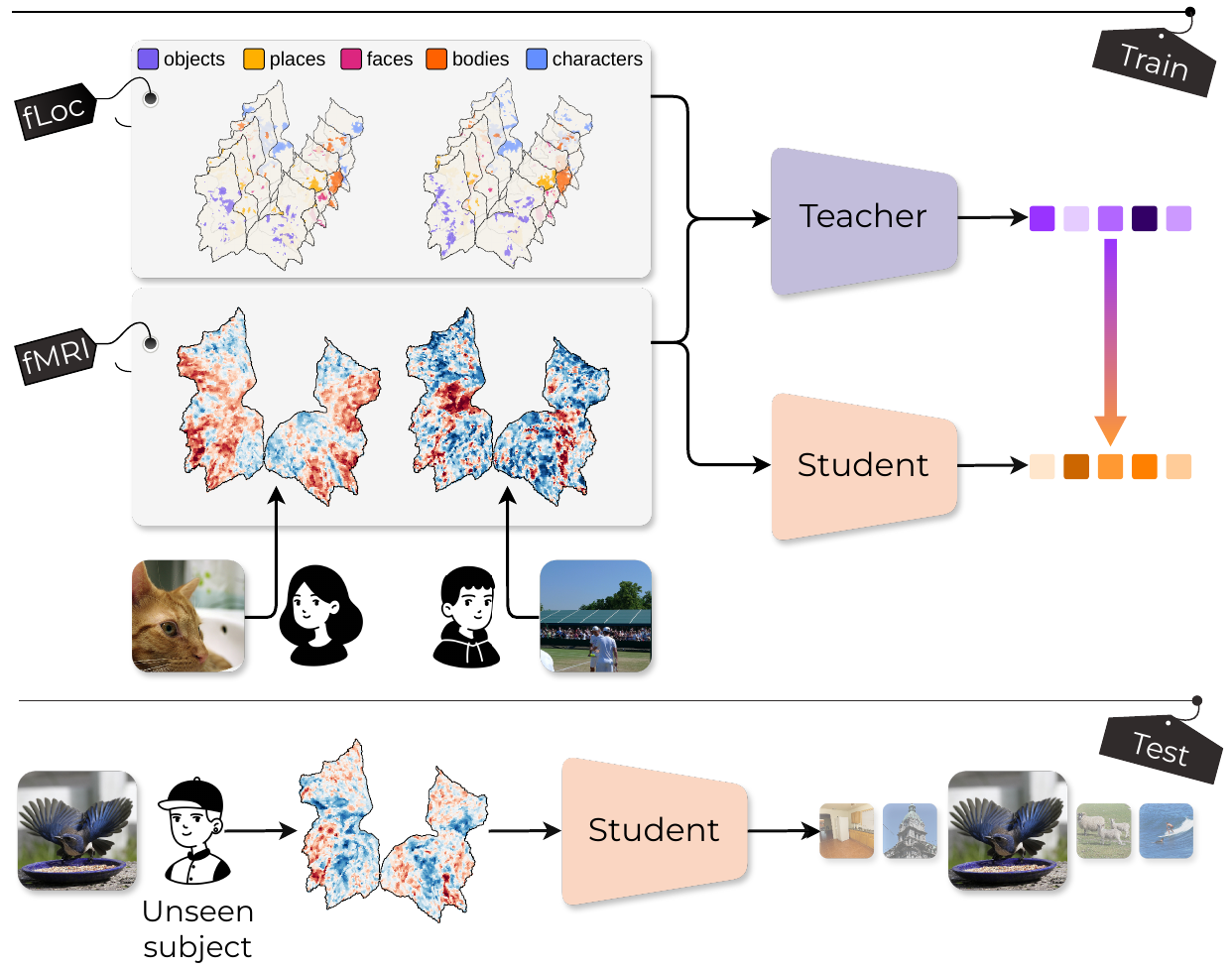}
    \caption{\textbf{Zero-shot brain-to-image retrieval with \ourmethod.} During training, the \hlbox{teachercol}{teacher} receives each subject's fMRI responses together with functional localizer (fLoc) maps, which identify \gradtext{category-selective regions} in the visual cortex, while the \hlbox{studentcol}{student} receives fMRI responses only and learns to match the \hlbox{teachercol}{teacher}'s representations through knowledge distillation. At test time, only the \hlbox{studentcol}{student} is used: given the brain activity of an unseen subject, it retrieves the viewed image among a set of candidates, without requiring paired data or fLoc maps from that subject.}
    \label{fig:teaser}
\end{figure}

Brain-to-image decoding aims to infer what a person sees from their brain activity, typically recorded with functional magnetic resonance imaging (fMRI).
Beyond its appeal, it provides a quantitative way to probe how the human brain represents visual information~\cite{naselaris2011encoding, raugel2026disentangling}, and opens up several potential applications in brain-computer interfaces, such as communication systems based on visual imagery~\cite{van2019towards, sitaram2007fmri}.

Decoding generally takes one of two forms: retrieval~\cite{kay2008identifying}, which identifies the viewed image among a set of candidates, and reconstruction~\cite{naselaris2009bayesian}, which generates an image from brain activity.
Both have benefited from advances on two fronts.
On one side, larger datasets and more powerful scanners have provided higher-quality brain recordings~\cite{allen2022massive, hebart2023things, chang2019bold5000}.
On the other, the rise of stronger vision-language and diffusion models~\cite{radford2021learning, simeoni2026dinov, rombach2022high} has provided richer image representations onto which the brain activity can be mapped. 

Despite this progress, generalizing across individuals remains challenging, as different subjects exhibit distinct brain activation patterns in response to the same visual stimulus~\cite{haxby2011common, haxby2020hyperalignment}. 
As a result, existing methods either train a separate model for each individual~\cite{ozcelik2023natural, scotti2023reconstructing, takagi2023high, chen2023seeing, 10.1145/3664647.3681229} or train a shared model across subjects that must be fine-tuned on new ones~\cite{pmlr-v235-scotti24a, gong2025mindtuner, huo2024neuropictor, wang2024mindbridge, li2026duala, dai2025mindaligner}.
Few-shot methods~\cite{nan2026meta, liu2026mindadapter} reduce the data needed from an unseen subject to a small number of samples.
Still, the need for paired data from each new subject remains, necessitating hours of costly and time-consuming scanner sessions. Recent work has explored zero-shot cross-subject decoding, removing the need for data from unseen subjects.
However, existing zero-shot approaches either focus on reconstruction~\cite{wang2025zebra, qian2026cross, huo2026pictorial, cui2025brainx} or struggle to generalize with a limited number of subjects~\cite{kong2025toward}.
Reliable zero-shot retrieval from limited training subjects thus remains an open challenge.

Beyond generalization, the choice between retrieval and reconstruction also affects how brain-to-image decoding performance is assessed.
Because modern reconstruction methods typically rely on pretrained image generators, a visually plausible output may reflect the generator's learned visual prior rather than faithful recovery of the stimulus~\cite{shirakawa2025spurious}.
Indeed, good reconstruction performance does not necessarily imply accurate brain-to-image alignment~\cite{scotti2023reconstructing}.
Retrieval, on the other hand, offers a more direct assessment of stimulus-specific decoding by avoiding the additional contribution of an image generator.

In this work, we focus on brain-to-image retrieval addressing the zero-shot cross-subject setting, where a single model must generalize to unseen individuals without subject-specific training data.
A central challenge is to learn representations that capture shared visual information despite differences in how it is organized across subjects.
Projecting brain responses into a common cortical surface~\cite{qian2023fmri} provides anatomical correspondence, yet does not fully account for differences in functional organization.
Functional localizer (fLoc) maps~\cite{saxe2006divide} complement anatomical alignment with functional information: obtained through an independent fMRI experiment~\cite{stigliani2015temporal}, they identify regions selective for categories such as faces, bodies, places, characters, and objects in each individual.
We posit that this information can guide the learning of representations that transfer across subjects.
However, fLoc maps require a dedicated acquisition and may not be available for every subject.
Relying on them at inference would limit the applicability of the model to subjects for whom a localizer session was acquired.
We therefore exploit them as privileged information~\cite{vapnik2015learning, lopez2015unifying} available only during training, and introduce \textit{Brain-to-Image Retrieval through Distillation} (\ourmethod), a teacher-student framework that uses knowledge distillation to transfer the benefit of fLoc to a model that sees only brain responses at test time, as shown in \cref{fig:teaser}.
The teacher receives both brain responses and functional localizer maps, while the student learns from brain responses alone, guided by the teacher's representations.
At inference, only the student is used, allowing retrieval for unseen subjects without functional localizer maps or subject-specific fine-tuning.

Experimental results show that \ourmethod substantially outperforms existing zero-shot cross-subject decoding methods on brain-to-image retrieval, improving Top-1/Top-5 retrieval accuracy by $+35.0/39.4\%$ points on average on the 7T NSD dataset~\cite{allen2022massive}.
Beyond in-domain performance, \ourmethod also generalizes out-of-domain: when transferred from NSD to subjects of the 3T BOLD5000 dataset~\cite{chang2019bold5000}, a considerably more challenging setting, it still improves over existing methods.
Ablations further show that improvements stem from distillation: although the student never receives functional localizer maps, it benefits from the functional information the teacher accesses during training.
Finally, when a small amount of data from the test subject is available, \ourmethod remains competitive with the state-of-the-art few-shot method~\cite{nan2026meta} while using $20\times$ fewer samples.

To summarize, our contributions are threefold:
\begin{itemize}
    \item We introduce \ourmethod, a teacher-student framework that uses functional localizer maps as privileged information. While prior work relies solely on fMRI responses to visual stimuli, we complement them with information about the functional organization of each individual's visual cortex, without requiring it at test time.
    \item We find that zero-shot cross-subject retrieval does not require large-scale data. \ourmethod learns from a handful of subjects, whereas prior work~\cite{kong2025toward} trains on more than a hundred, and it retains most of its accuracy even when training data is reduced further.
    \item We show that \ourmethod achieves state-of-the-art retrieval accuracy on unseen subjects, outperforming existing zero-shot cross-subject methods on retrieval both in-domain on NSD and out-of-domain on BOLD5000.
\end{itemize}

%% file: sec/2_related.tex
\section{Related work}
\label{sec:related}

\noindent\textbf{Cross-subject brain-to-image decoding.} Brain-to-image decoding aims to retrieve and reconstruct perceived visual stimuli from fMRI neural activity. 
Early methods~\cite{ozcelik2023natural, scotti2023reconstructing, takagi2023high, chen2023seeing, 10.1145/3664647.3681229} train a separate model for each subject.
Cross-subject approaches~\cite{pmlr-v235-scotti24a, gong2025mindtuner, huo2024neuropictor, wang2024mindbridge, li2026duala, dai2025mindaligner} train a single model on multiple individuals, learning a shared space across them; however, they still require fine-tuning for unseen subjects.
BrainCoDec~\cite{nan2026meta, yu2026meta} frames few-shot cross-subject decoding as in-context learning, adapting to a new subject without fine-tuning, using a support set of its image-fMRI pairs.
Zero-shot methods go a step further, removing the need for paired data from the new subject altogether.
ZEBRA~\cite{wang2025zebra}, BrainX~\cite{cui2025brainx}, The Pictorial Cortex~\cite{huo2026pictorial} and X-MinD~\cite{qian2026cross} map fMRI responses into a shared 2D cortical surface and target image reconstruction, while zero-shot retrieval remains largely unexplored.
Closer to this setting, TGBD~\cite{kong2025toward} investigates how many training subjects are needed to generalize to unseen individuals, reaching generalization on one test subject by training on 167 subjects of the HCP dataset~\cite{van2013wu}.
However, when training on six subjects of NSD~\cite{allen2022massive}, performance drops to chance, showing that cross-subject generalization remains an open problem.

\noindent\textbf{Functional alignment.}
Different subjects encode the same visual information in distinct cortical topographies, reflecting structural and functional differences across people~\cite{haxby2011common, haxby2020hyperalignment}, even when brains are mapped into a common cortical surface~\cite{fischl1999high, sabuncu2010function, thual2022aligning}.
Functional alignment methods address this variability by mapping each subject into a common space defined by shared patterns of brain activity rather than anatomy~\cite{chen2015reduced, huang2021learning, haxby2011common, haxby2020hyperalignment, nastase2019measuring, busch2021hybrid}.
Such approaches typically require subjects to experience the same set of stimuli to learn an alignment mapping, which limits their applicability to new subjects that need to see these images.
Connectivity-based methods~\cite{conroy2009fmri, guntupalli2018computational} instead align functional connectivity profiles across individuals without needing shared stimuli, but still requiring a subject-specific topographic-based transformation.
In contrast, our method uses functional information only during training and requires nothing beyond brain responses at test time.

\noindent\textbf{Knowledge distillation with privileged information}. Knowledge distillation~\cite{ba2014deep, buciluǎ2006model, hinton2015distilling} transfers knowledge from a large teacher network to a smaller student, with both typically receiving the same input.
In some scenarios, however, additional information is available during training but not at test time, a setting formalized by the learning using privileged information paradigm~\cite{vapnik2015learning}. 
Knowledge distillation with privileged information~\cite{lopez2015unifying} combines the two ideas: a teacher trained with additional information guides a student that only accesses the regular input.
The teacher may receive the privileged information alone, or together with the regular input~\cite{xu2020privileged}.
Distillation schemes can be grouped into three categories~\cite{gou2021knowledge}: offline, where knowledge is transferred from a pretrained teacher; online, where teacher and student are trained jointly; and self-distillation, where a single network acts as both.
Online distillation is typically preferred when large-capacity teachers are not available~\cite{zhang2018deep, chen2020online}.
Our work builds on this framework: subject-specific information is used as privileged information during training, without requiring it at test time.

%% file: sec/3_method.tex
\section{Method}
\label{sec:method}

\begin{figure*}[t]
    \centering
    \includegraphics[width=0.9\linewidth]{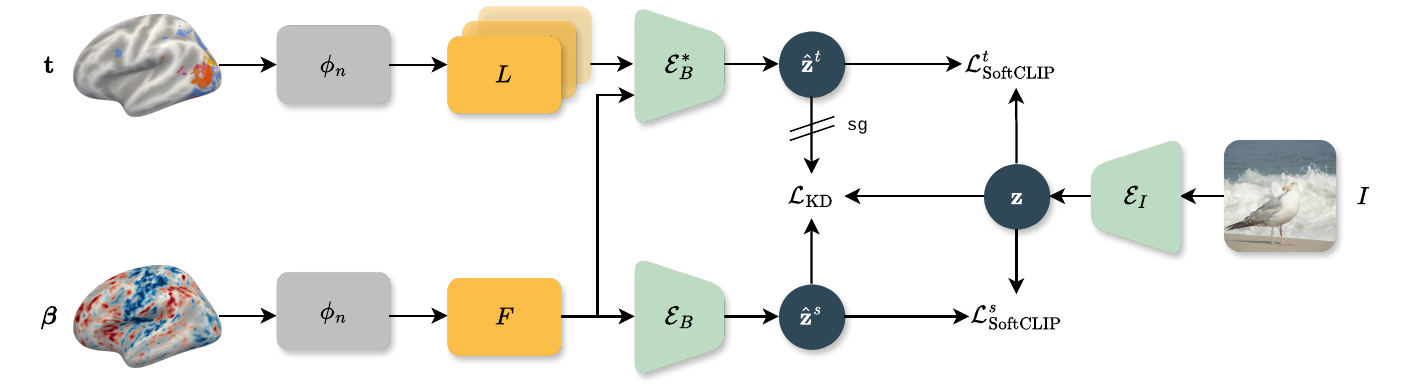}
    \caption{\textbf{Overview of \ourmethod.} We project each brain response $\boldsymbol{\beta}$ into a common cortical surface with a subject-specific mapping $\phi_n$, obtaining a 2D flatmap $F$, restricted to the visual cortex. We project the subject's fLoc maps $\textbf{t}$ with the same $\phi_n$ and stack them into a subject-specific map $L$. The student $\mathcal{E}_B$ receives only $F$, while the teacher $\mathcal{E}_B^*$ receives both $F$ and $L$. Both are trained jointly to align their predicted embeddings, $\hat{\mathbf{z}}^\student$ and $\hat{\mathbf{z}}^\teacher$, with the embeddings $\mathbf{z}$ from the frozen image encoder $\mathcal{E}_I$. The student is distilled from the teacher through $\mathcal{L}_{\text{KD}}$, with gradients stopped (sg) on the teacher side. At test time, only the student is used, without fLoc maps for unseen subjects.}
    \label{fig:method}
\end{figure*}

In this section, we present Brain-to-Image Retrieval through Distillation (\ourmethod), illustrated in~\cref{fig:method}.
We first formalize the problem and introduce notation and setting (\cref{sec:prob}). 
We then propose our approach (\cref{sec:ourbaseline}), first conducting a motivating experiment (\cref{sec:oracle}) to investigate the role of subject-specific functional information in cross-subject retrieval. Finally, building on these findings, we introduce a distillation framework that leverages functional localizer maps as privileged information during training, without requiring them at inference time (\cref{sec:ourmethod}).

\subsection{Problem formulation}\label{sec:prob}
\textbf{Task.}
Brain decoding aims to recover the image a subject is viewing from their brain activity.
It is generally framed as reconstruction or retrieval, and we focus on retrieval.
The task can be defined in both directions: brain-to-image retrieval identifies, among a set of candidates, the image that evoked a given brain response; image-to-brain retrieval identifies the response evoked by a presented stimulus.
Previous methods addressed this problem by training a separate model for each subject~\cite{scotti2023reconstructing}, or by pretraining on multiple subjects and fine-tuning on a held-out one~\cite{pmlr-v235-scotti24a}.
We tackle \emph{zero-shot cross-subject retrieval}, where a single model is trained on a set of subjects and applied to unseen ones without any subject-specific fine-tuning.

\noindent\textbf{Notation.}
Let $\mathcal{I}$ be the space of images, and let $n\in \{ 1,\dots,N \}$ index a subject.
For each subject $n$, let $\mathcal{V}_n$ be the set of voxels and $\mathcal{I}_n \subset \mathcal{I}$ the set of images they viewed.
We define $\mathcal{B}_n$ as the space of fMRI responses of subject $n$, where each response corresponds to normalized single-trial beta estimates obtained with GLMSingle~\cite{prince2022improving}.
We denote by $\mathcal{D}_n = \{ ( I, \boldsymbol{\beta} ) : I \in \mathcal{I}_n, \boldsymbol{\beta} \in \mathcal{B}_n\}$ the set of image-response pairs of subject $n$.
Here $\boldsymbol{\beta}$ is the response recorded while viewing image $I$, whose \mbox{$i$-th} entry is the response amplitude of voxel $i\in \mathcal{V}_n$.
For notational simplicity, we omit the dependence of $\boldsymbol{\beta}$ on the subject and the viewed image.

\noindent\textbf{Setting.}
A pretrained image encoder $\imgencoder: \mathcal{I} \to \mathcal{Z}$ maps each image into an embedding $\mathbf{z} = \imgencoder(I)$.
We train a brain encoder $\brainencoder$, shared across all subjects, that maps a response from any subject into the same embedding space $\mathcal{Z}$. 
In the zero-shot setting, $\brainencoder$ is trained on $D_1,\dots,D_{N-1}$ and evaluated on subject $N$, whose data are never seen during training.
At test time, retrieval is performed by ranking candidates by the distance between brain and image embeddings.

\subsection{Treating brain responses as images}
\label{sec:ourbaseline}

\noindent\textbf{Shared anatomical representation.} Brain responses from different subjects do not lie in the same space, as both the voxels and their cardinality $|\mathcal{V}_n|$ differ across subjects.
Following previous work~\cite{qian2023fmri}, we represent each brain response as a 2D flatmap on the common cortical surface fsLR32k~\cite{glasser2013minimal}.
Formally, this projection is a subject-specific mapping $\phi_n: \mathcal{B}_n \to \mathcal{F}$ from the subject's response space into the space of 2D flatmaps.
Its input space depends on the subject, but its output space is shared, with each pixel corresponding to the same location on the same template across subjects.
As in prior work~\cite{huo2024neuropictor}, we restrict the flatmap to the visual cortex, which carries most of the information about the viewed image.
We denote by $F = \phi_n (\boldsymbol{\beta})$ the flatmap of response $\boldsymbol{\beta}$.
Requiring only the subject's brain data, the mapping can be computed for unseen subjects without any paired stimulus-response data.

\noindent\textbf{Shared vision encoder.} Once fMRI responses from different individuals are mapped into 2D flatmaps of the same size, a shared brain encoder $\brainencoder: \mathcal{F} \to \mathcal{Z}$, without subject-specific parameters, can be used to process them. 
This also allows us to initialize $\brainencoder$ from the same pretrained model as $\imgencoder$, so that the brain encoder inherits visual representations learned through large-scale pretraining on natural images, on far more data than available neuroimaging datasets.
This choice aligns with recent findings showing that vision foundation models on brain signals mapped into 2D outperform models pretrained on brain data~\cite{wang2026flatclip, li2026standing}.
Specifically, we replace the pretrained backbone's RGB patch embedding layer with a single-channel layer to accommodate the fMRI flatmaps.
A projection head maps the backbone output into the embedding space of $\imgencoder$, so that $\hat{\mathbf{z}}= \brainencoder(F)$.

\subsection{A motivating experiment}\label{sec:oracle}
Projecting responses into a common flatmap aligns subjects anatomically, but not functionally: the same pixel corresponds to the same cortical location across subjects, but not necessarily to the same functional role.
We hypothesize that retrieval on unseen subjects would improve if their functional organization were known.
We test this by giving the brain encoder additional information about each subject's functional organization, in the form of functional localizer (fLoc) maps~\cite{saxe2006divide, stigliani2015temporal}.
These maps identify category-selective regions in each subject's visual cortex, which are consistent across individuals, but their precise spatial location may vary~\cite{nieto2012subject}.
They are obtained with a dedicated experiment in which every subject views the same set of images from a fixed set of categories $\mathcal{C}$ (faces, bodies, places, characters, objects).
For each category $c \in \mathcal{C}$ and subject $n$, the fLoc map $\mathbf{t}_{c,n} \in \mathbb{R}^{|\mathcal{V}_n|}$ assigns to every voxel a $t$-statistic measuring how selectively it responds to $c$ relative to all the other categories.

We project each map into the 2D space with the mapping introduced in~\cref{sec:ourbaseline}, and concatenate the outputs across categories.
This results in
\begin{equation}
    L = \left[\phi_n( \mathbf{t}_{c,n} )\right]_{c\in\mathcal{C}} \in \mathbb{R}^{|\mathcal{C}| \times H \times W},
\end{equation}
which is pixel-aligned with the brain responses.
Unlike the flatmap $F$, $L$ does not depend on the presented stimulus, so it is computed once per subject.

\begin{wrapfigure}{r}{0.45\linewidth}
  \centering
  \includegraphics[width=\linewidth]{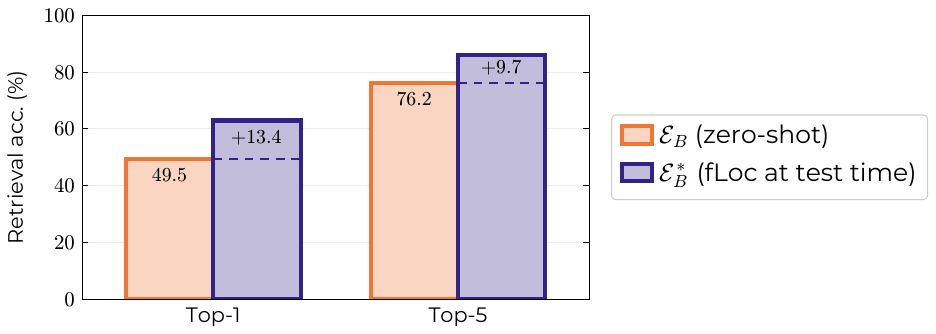}
  \caption{\textbf{Effect of functional localizer maps.} We report brain-to-image Top-1 and Top-5 accuracy (\%) on the held-out subject for the brain encoders $\brainencoder$ and $\brainencoderfloc$, which additionally receives fLoc maps at test time.}
  \label{fig:oracle}
\end{wrapfigure}

We augment the brain encoder $\brainencoder$ with an additional patch embedding layer for the fLoc maps, assuming they are available for both the training subjects $\{1,\dots,N-1\}$ and the held-out subject $N$.
We add the output of this layer to that of the response outputs, while the rest of the backbone remains unchanged.
We initialize this layer to zero, so that training starts from the same model as without fLoc maps.
We denote the resulting encoder as $\brainencoderfloc$.

This setting assumes that fLoc maps are available for all subjects, \emph{\ie test included}, breaking the zero-shot constraint. We treat it as a reference that measures how much knowledge of a subject's functional organization helps.
As shown in~\cref{fig:oracle}, adding fLoc maps improves retrieval on the held-out subject, confirming that this prior is informative.

\subsection{\ourmethod: distillation with privileged information} \label{sec:ourmethod}
The experiment in~\cref{sec:oracle} shows that subject-specific functional information improves retrieval on unseen subjects.
However, fLoc maps are available only for training subjects and not for the unseen subjects encountered at test time. We adopt the learning using privileged information paradigm~\cite{vapnik2015learning, lopez2015unifying}: a teacher network exploits the fLoc maps during training to guide a student that receives only the brain responses.
The student is the brain encoder $\brainencoder$ described in~\cref{sec:ourbaseline}, while the teacher has the same architecture as the encoder $\brainencoderfloc$, which additionally receives the fLoc maps.
For an image-response pair from subject $n$, the predicted embeddings are $\hat{\mathbf{z}}^{\student} = \brainencoder(F)$ and $\hat{\mathbf{z}}^{\teacher} = \brainencoderfloc(F, L)$.
These models are initialized from the same weights and are trained jointly, while the image encoder $\imgencoder$ is kept frozen.
Joint training exposes the student to the teacher's evolving predictions, a form of distillation that has proven beneficial even between methods of the same capacity~\cite{zhang2018deep}.

Both brain encoders are trained with the symmetric SoftCLIP loss~\cite{scotti2023reconstructing}, which replaces hard targets in CLIP's contrastive objective~\cite{radford2021learning} with soft ones derived from similarities among image embeddings, such that semantically similar images in the batch are not pushed away as negatives.
We denote by $\mathcal{L}^{\student}_{\text{SoftCLIP}}$ and $\mathcal{L}^{\teacher}_{\text{SoftCLIP}}$ the losses computed with the student and teacher embeddings, respectively.

In addition, the student learns to match the privileged teacher's similarity distribution in both retrieval directions.
Given a batch of image-response pairs, let $\hat{\mathbf{z}}^{\mathcal{M}}_i$ be the brain embedding of the $i$-th pair predicted by model $\mathcal{M} \in \{\student, \teacher\}$, and $\mathbf{z}_i$ the corresponding image embedding.
We compute the softmax-normalized brain-to-image and image-to-brain similarities as:
\begin{equation}
    p_{j}^{\mathcal{M}}(\hat{\mathbf{z}}_i^{\mathcal{M}}) = \frac{\exp\Bigl( \frac{\langle\hat{\mathbf{z}}_i^{\mathcal{M}}, \mathbf{z}_j\rangle}{\tau} \Bigr)}{\sum_k \exp\Bigl( \frac{\langle\hat{\mathbf{z}}_i^{\mathcal{M}}, \mathbf{z}_k\rangle}{\tau} \Bigr)} \qquad \qquad 
    q_{j}^{\mathcal{M}}(\mathbf{z}_i) = \frac{\exp\Bigl( \frac{\langle\mathbf{z}_i,\hat{\mathbf{z}}_j^{\mathcal{M}}\rangle}{\tau} \Bigr)}{\sum_k \exp\Bigl( \frac{\langle\mathbf{z}_i,\hat{\mathbf{z}}_k^{\mathcal{M}}\rangle}{\tau} \Bigr)},
    \label{eq:similarities}
\end{equation}
where $\langle\cdot, \cdot\rangle$ is the cosine similarity, $\tau$ the distillation temperature, and all indices run over the sampled pairs.
We use a bidirectional distillation loss based on the Kullback–Leibler divergence $D_{\mathrm{KL}}$:
\begin{equation}
    \mathcal{L}_{\mathrm{KD}}=
    \frac{1}{2}\mathbb{E}_i
    \Bigl[D_{\mathrm{KL}}\left(
    \text{sg}(\mathbf{p}^{\teacher}(\hat{\mathbf{z}}_i^{\teacher}))\Vert \mathbf{p}^{\student}(\hat{\mathbf{z}}_i^{\student})
    \right)+D_{\mathrm{KL}}\left(
    \text{sg}(\mathbf{q}^{\teacher}(\mathbf{z}_i))\Vert \mathbf{q}^{\student}(\mathbf{z}_i)
    \right)
    \Bigr],
\label{eq:kd_loss}
\end{equation}
where $\mathbb{E}_i$ denotes the average over pairs and $\text{sg}(\cdot)$ the stop-gradient operator.
The teacher distributions are thus treated as fixed targets.
The distillation loss updates only the student, while the teacher learns through its own $\mathcal{L}^{\teacher}_{\text{SoftCLIP}}$ loss.
Therefore, the overall training objective is
\begin{equation}
    \mathcal{L} =
    \mathcal{L}_{\text{SoftCLIP}}^{\student} + 
    \mathcal{L}_{\text{SoftCLIP}}^{\teacher} + 
    \mathcal{L}_{\text{KD}}.
\end{equation}

%% file: sec/4_exp.tex
\section{Experiments}
\label{sec:exp}

\input{tables/zeroshot_maintable}

\noindent\textbf{Datasets.}
We evaluate \ourmethod \textit{in-domain} on NSD~\cite{allen2022massive}, a large-scale 7T fMRI dataset in which eight subjects (S1-S8) viewed natural images from COCO~\cite{lin2014microsoft}. 
Each participant viewed 9,000-10,000 images over 30-40 scan sessions over one year.  
To assess \textit{out-of-domain} generalization, we also evaluate on BOLD5000~\cite{chang2019bold5000}, which differs from NSD in scanner (3T), resolution, timing, stimuli, and subjects. 
Four subjects (CSI1-CSI4) viewed $\sim$5,000 images each, drawn from COCO~\cite{lin2014microsoft}, SUN~\cite{xiao2010sun}, and ImageNet~\cite{5206848}. 

\noindent\textbf{Baselines.} 
For both \textit{in-domain} and \textit{out-of-domain} experiments, we compare against zero- and few-shot approaches. 
In the zero-shot setting, we introduce a baseline, referred to as \baseline, which consists of the student branch of \ourmethod trained without the teacher.
We also adapt for retrieval the zero-shot cross-subject reconstruction methods with code available, namely ZEBRA~\cite{wang2025zebra}.
We provide details on the adaptation in the \suppmat~
In the few-shot setting we compare against BrainCoDec~\cite{nan2026meta}, and the baselines reported therein, \ie MindEye2~\cite{pmlr-v235-scotti24a} and TGBD~\cite{kong2025toward}. 

\noindent\textbf{Metrics and evaluation protocol.}
We report brain-to-image retrieval performance using Top-$k$ accuracy (\%) and mean rank, which is the average position of the ground-truth image when candidates are sorted by decreasing similarity.

For \textit{in-domain}, we adopt a leave-one-subject-out protocol.
In the zero-shot setting, following ZEBRA~\cite{wang2025zebra}, we train on seven subjects and test on the held-out one.
In the few-shot setting, following BrainCoDec~\cite{nan2026meta}, we restrict to the four subjects who completed all sessions (S1, S2, S5, and S7), training on three of them and testing on the fourth.
We repeat the procedure for every held-out subject.
Following established work~\cite{pmlr-v235-scotti24a}, we use the $\sim$1,000 images shared across subjects as test set, excluding them from the training.

For \textit{out-of-domain}, we train on seven NSD subjects (from S2 to S8) and evaluate on the three BOLD5000 subjects (CSI1, CSI2, and CSI3) who completed all sessions, in both the zero- and few-shot settings.
To this end, we define a support/test split of BOLD5000.
We set aside all BOLD5000 COCO images that do not overlap with the NSD shared set.
The support set, used for few-shot adaptation, is drawn exclusively from these.
The test set, used for both zero-shot and few-shot evaluation, contains all the remaining BOLD5000 images, avoiding leakage.

Following an established protocol~\cite{pmlr-v235-scotti24a,scotti2023reconstructing}, we rank each sample against 300 candidate images, and report metrics averaged over 30 different candidate sets.
We report Top-1 and Top-5 accuracy for \textit{in-domain}, and Top-5 and Top-10 accuracy for \textit{out-of-domain}, where the cross-dataset setting makes retrieval considerably more challenging.

\noindent\textbf{Implementation details.}
\ourmethod is trained on four NVIDIA H100 64GB GPUs with a global batch size of 128.
We initialize both the image and brain encoders with DINOv3 (ViT-L/16)~\cite{simeoni2026dinov}, keeping the image encoder frozen. 
We set the distillation temperature to $\tau=0.01$.
We provide the remaining implementation details in the \suppmat

\begin{figure*}[t]
  \centering
  \includegraphics[width=1\textwidth]{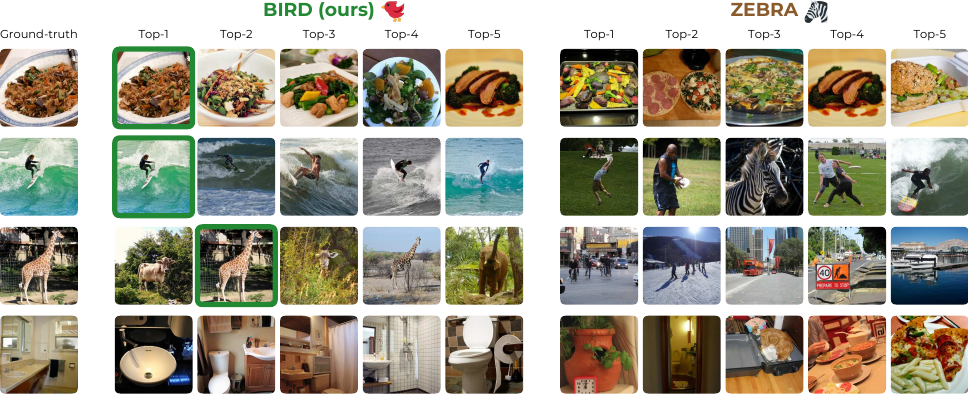}
      \caption{\textbf{Zero-shot brain-to-image retrieval on NSD~\cite{allen2022massive} for S1.} We show Top-5 images retrieved by \hlbox{methodcol}{\ourmethod} and \hlbox{zebra}{ZEBRA}~\cite{wang2025zebra} out of 982 test images. Green boxes mark correct retrieval. Even when it misses an exact match, \ourmethod retrieves semantically similar images.}
  \label{fig:qualitative}
\end{figure*}

\subsection{In-domain retrieval}
\noindent\textbf{Zero-shot.}
\Cref{tab:zeroshot} reports zero-shot retrieval results on NSD.
\ourmethod outperforms ZEBRA on every subject and metric, with $+35.0/39.4\%$ points on average in Top-1/Top-5 accuracy.
It further improves over \baseline on all subjects ($+7.9/7.0\%$ points in Top-1/Top-5 accuracy), which we attribute to distilling the teacher's knowledge of the fLoc maps into the student.
We analyze this improvement further in~\cref{sec:ablations}.
\Cref{fig:qualitative} shows retrieval examples when the held-out subject is S1.
For each fMRI response, we show the ground-truth image and the Top-5 images retrieved by \ourmethod and ZEBRA~\cite{wang2025zebra}.
The examples are selected to illustrate successes and failures.
When \ourmethod fails to retrieve the exact image, it still retrieves semantically similar images.
We further report image-to-brain metrics and evaluation on the full test set in the \suppmat

\begin{wrapfigure}{r}{0.42\linewidth}
    \vspace{-12pt}
    \centering
    \includegraphics[width=\linewidth]{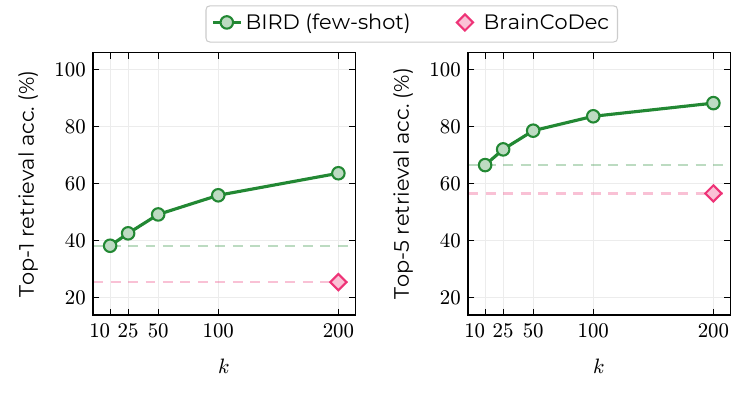}
    \caption{\textbf{Effect of support set size $k$.} We report brain-to-image Top-1 and Top-5 accuracy on subject S1 as a function of the support set size $k$. Dashed lines mark \hlbox{methodcol}{\ourmethod}
    at $k=10$ and \hlbox{braincodec}{BrainCoDec}~\cite{nan2026meta} at $k=200$.}
    \label{fig:support_set}
    \vspace{-8pt}
\end{wrapfigure}

\input{tables/fewshot_maintable}

\noindent\textbf{Few-shot.}
\Cref{tab:fewshot} shows few-shot retrieval results on NSD.
In this setting, \ourmethod has access to a support set of $k$ fMRI samples from the training split of the test subject, which is used to fine-tune only the student model.
We follow BrainCoDec~\cite{nan2026meta} and use a support set of size $k=200$. 
At matched support set size, \baseline already outperforms few-shot methods in Top-1 and Top-5 accuracy on all subjects, and \ourmethod improves further, with average gains of $+29.0/25.4\%$ points over BrainCoDec.
Finally,~\cref{fig:support_set} illustrates \ourmethod's performance as the support set size grows, showing that it outperforms BrainCoDec at just $k=10$.

\subsection{Out-of-domain retrieval}
\Cref{tab:bold5000-zero-fewshot} reports zero- and few-shot retrieval results on BOLD5000. 
In the zero-shot setting, \ourmethod outperforms ZEBRA~\cite{wang2025zebra} on all subjects, with $+2.2/3.0\%$ points on average in Top-5/Top-10 accuracy, and improves over \baseline by $+0.9/1.1\%$ points.
Since fLoc maps are used only during training on NSD, these results indicate that the knowledge the student distills from the teacher transfers to a new dataset, despite differences in subjects, scanner and stimuli.
As in the in-domain few-shot setting, we adapt the model using a support set of size $k = 200$ from the test subject.
\ourmethod again surpasses \baseline on all subjects, with average gains of $+2.2/2.4\%$ points.

\input{tables/bold_maintable}

%% file: tables/zeroshot_maintable.tex
\begin{table*}[t]
\centering
\caption{\textbf{Zero-shot brain-to-image retrieval performance on NSD~\cite{allen2022massive}.} We report brain-to-image Top-1, Top-5 accuracy ($\%$) and mean rank (MR) metrics for subjects S1, S2, S5 and S7, which are unseen during training. All methods are trained on seven subjects. Metrics are reported as mean $\pm$ std over 30 repetitions on a 300-sample subset of the subject's test set.}
\label{tab:zeroshot}
\scriptsize
\setlength{\tabcolsep}{3pt}

\reftable{
\begin{NiceTabular}{l *{12}{c} | *{3}{c}}
\toprule[2\arrayrulewidth]
& \multicolumn{3}{c}{Subject S1}
& \multicolumn{3}{c}{Subject S2}
& \multicolumn{3}{c}{Subject S5}
& \multicolumn{3}{c}{Subject S7}
& \multicolumn{3}{c}{Mean} \\
\cmidrule(lr){2-4}
\cmidrule(lr){5-7}
\cmidrule(lr){8-10}
\cmidrule(lr){11-13}
\cmidrule(lr){14-16}
Model & Top-1 $\uparrow$ & Top-5 $\uparrow$ & MR $\downarrow$
& Top-1 $\uparrow$ & Top-5 $\uparrow$ & MR $\downarrow$
& Top-1 $\uparrow$ & Top-5 $\uparrow$ & MR $\downarrow$
& Top-1 $\uparrow$ & Top-5 $\uparrow$ & MR $\downarrow$
& Top-1 $\uparrow$ & Top-5 $\uparrow$ & MR $\downarrow$ \\
\midrule[2\arrayrulewidth]

ZEBRA~\cite{wang2025zebra}
& \ms{16.2}{1.6} & \ms{40.9}{1.8} & \ms{21.1}{1.2}
& \ms{13.5}{1.4} & \ms{35.7}{2.0} & \ms{23.6}{1.5}
& \ms{11.3}{1.4} & \ms{33.2}{2.2} & \ms{25.7}{1.4}
& \ms{8.7}{1.5} & \ms{25.3}{2.3} & \ms{39.5}{2.5}
& 12.4 & 33.8 & 27.5 \\

\baseline
& \ms{49.5}{2.2} & \ms{76.2}{1.5} & \ms{7.3}{0.6}
& \ms{52.1}{2.7} & \ms{80.0}{2.2} & \ms{5.5}{0.6}
& \ms{32.6}{1.6} & \ms{61.5}{1.9} & \ms{12.2}{1.1}
& \ms{23.7}{2.2} & \ms{47.2}{2.3} & \ms{23.5}{1.9}
& 39.5 & 66.2 & 12.1 \\

\rowcolormethod
\ourmethod
& \textbf{\ms{60.8}{2.5}} & \textbf{\ms{84.3}{1.6}} & \textbf{\ms{4.8}{0.5}}
& \textbf{\ms{63.4}{2.7}} & \textbf{\ms{86.5}{1.6}} & \textbf{\ms{3.9}{0.4}}
& \textbf{\ms{38.0}{2.3}} & \textbf{\ms{69.1}{2.3}} & \textbf{\ms{9.3}{1.1}}
& \textbf{\ms{27.2}{2.5}} & \textbf{\ms{52.9}{2.7}} & \textbf{\ms{19.2}{1.5}}
& \textbf{47.4} & \textbf{73.2} & \textbf{9.3} \\

\bottomrule[2\arrayrulewidth]
\end{NiceTabular}%
}
\end{table*}

%% file: tables/fewshot_maintable.tex
\begin{table*}[t]
\centering
\caption{\textbf{Few-shot brain-to-image retrieval performance on NSD~\cite{allen2022massive}.} We report brain-to-image Top-1, Top-5 accuracy ($\%$) and mean rank (MR) metrics for subjects S1, S2, S5 and S7. Following BrainCoDec~\cite{nan2026meta}, metrics are reported as mean $\pm$ std over 30 repetitions on a 300-sample subset of the subject's test set.}
\label{tab:fewshot}
\scriptsize
\setlength{\tabcolsep}{3pt}

\fittable{%
\begin{NiceTabular}{l *{12}{c} | *{3}{c}}
\toprule[2\arrayrulewidth]
& \multicolumn{3}{c}{Subject S1}
& \multicolumn{3}{c}{Subject S2}
& \multicolumn{3}{c}{Subject S5}
& \multicolumn{3}{c}{Subject S7}
& \multicolumn{3}{c}{Mean} \\
\cmidrule(lr){2-4}
\cmidrule(lr){5-7}
\cmidrule(lr){8-10}
\cmidrule(lr){11-13}
\cmidrule(lr){14-16}
Model & Top-1 $\uparrow$ & Top-5 $\uparrow$ & MR $\downarrow$
& Top-1 $\uparrow$ & Top-5 $\uparrow$ & MR $\downarrow$
& Top-1 $\uparrow$ & Top-5 $\uparrow$ & MR $\downarrow$
& Top-1 $\uparrow$ & Top-5 $\uparrow$ & MR $\downarrow$
& Top-1 $\uparrow$ & Top-5 $\uparrow$ & MR $\downarrow$ \\
\midrule[2\arrayrulewidth]

MindEye2~\cite{pmlr-v235-scotti24a}
& \ms{4.1}{1.4} & \ms{12.9}{2.6} & \ms{24.7}{2.1}
& \ms{3.8}{1.1} & \ms{10.7}{3.1} & \ms{25.1}{2.4}
& \ms{2.9}{1.2} & \ms{9.6}{3.6} & \ms{26.0}{3.1}
& \ms{2.5}{1.6} & \ms{6.5}{2.9} & \ms{25.6}{2.7}
& 3.3 & 9.9 & 25.4 \\

TGBD~\cite{kong2025toward}
& \ms{1.3}{0.2} & \ms{3.9}{1.3} & \ms{48.5}{2.9}
& \ms{0.6}{0.1} & \ms{2.3}{0.9} & \ms{50.9}{3.1}
& \ms{0.8}{0.2} & \ms{3.3}{1.0} & \ms{47.1}{3.2}
& \ms{0.4}{0.1} & \ms{1.4}{0.8} & \ms{49.5}{2.4}
& 0.8 & 2.7 & 49.0 \\

BrainCoDec~\cite{nan2026meta}
& \ms{25.5}{3.0} & \ms{56.6}{3.2} & \ms{4.4}{0.5}
& \ms{22.9}{3.0} & \ms{52.4}{4.1} & \ms{4.2}{0.3}
& \ms{23.2}{2.6} & \ms{55.8}{2.5} & \textbf{\ms{3.9}{0.3}}
& \ms{19.2}{2.4} & \ms{51.2}{3.5} & \textbf{\ms{3.7}{0.3}}
& 22.7 & 54.0 & \textbf{4.1} \\

\baseline
& \ms{55.7}{2.3} & \ms{83.9}{1.7} & \ms{3.9}{0.4}
& \ms{58.6}{2.6} & \ms{85.6}{2.0} & \ms{3.9}{0.4}
& \ms{36.2}{2.0} & \ms{68.9}{2.0} & \ms{8.7}{1.0}
& \ms{36.7}{2.5} & \ms{65.3}{2.0} & \ms{11.0}{1.0}
& 46.8 & 75.9 & 6.9 \\

\rowcolormethod
\ourmethod
& \textbf{\ms{63.7}{2.0}} & \textbf{\ms{88.3}{1.3}} & \textbf{\ms{3.4}{0.4}}
& \textbf{\ms{62.8}{2.8}} & \textbf{\ms{89.8}{1.8}} & \textbf{\ms{2.9}{0.3}}
& \textbf{\ms{40.9}{2.0}} & \textbf{\ms{70.5}{1.9}} & \ms{8.4}{1.0}
& \textbf{\ms{39.3}{2.9}} & \textbf{\ms{69.0}{2.0}} & \ms{10.3}{1.1}
& \textbf{51.7} & \textbf{79.4} & 6.2 \\

\bottomrule[2\arrayrulewidth]
\end{NiceTabular}%
}
\end{table*}

%% file: tables/bold_maintable.tex
\begin{table}[h]
\centering
\caption{\textbf{Zero- and few-shot brain-to-image retrieval performance on BOLD5000~\cite{chang2019bold5000}.} We report brain-to-image Top-5 and Top-10 accuracy ($\%$) for subjects CSI1, CSI2, and CSI3. All models are trained on seven NSD~\cite{allen2022massive} subjects. Metrics are reported as mean $\pm$ std over 30 repetitions on a 300-sample subset of the subject's test set. }
\label{tab:bold5000-zero-fewshot}
\scriptsize
\setlength{\tabcolsep}{3pt}

\begin{NiceTabular}{X[l] *{6}{c} | *{2}{c}}[width=\linewidth]
\toprule[2\arrayrulewidth]
& \multicolumn{2}{c}{Subject CSI1}
& \multicolumn{2}{c}{Subject CSI2}
& \multicolumn{2}{c}{Subject CSI3}
& \multicolumn{2}{c}{Mean} \\
\cmidrule(lr){2-3}
\cmidrule(lr){4-5}
\cmidrule(lr){6-7}
\cmidrule(lr){8-9}
Model & Top-5 $\uparrow$ & Top-10 $\uparrow$
& Top-5 $\uparrow$ & Top-10 $\uparrow$
& Top-5 $\uparrow$ & Top-10 $\uparrow$
& Top-5 $\uparrow$ & Top-10 $\uparrow$ \\
\midrule[2\arrayrulewidth]

\rowcolor{gray!10}
\textit{Zero-shot} &&&&&&&& \\
ZEBRA~\cite{wang2025zebra}
& \ms{5.8}{1.2} & \ms{10.3}{1.4}
& \ms{4.8}{1.3} & \ms{9.2}{1.4}
& \ms{6.1}{1.1} & \ms{11.5}{1.5}
& 5.6 & 10.3 \\

\baseline
& \ms{8.0}{1.2} & \ms{13.9}{1.6}
& \ms{5.1}{1.1} & \ms{9.9}{1.2}
& \ms{7.6}{1.7} & \ms{12.9}{2.1}
& 6.9 & 12.2 \\

\rowcolormethod
\ourmethod
& \textbf{\ms{9.0}{1.6}} & \textbf{\ms{15.4}{1.9}}
& \textbf{\ms{5.5}{0.9}} & \textbf{\ms{10.1}{1.8}}
& \textbf{\ms{9.0}{1.7}} & \textbf{\ms{14.5}{1.9}}
& \textbf{7.8} & \textbf{13.3} \\

\rowcolor{gray!10}
\textit{Few-shot} &&&&&&&& \\
\baseline
& \ms{12.3}{1.6} & \ms{20.8}{2.3}
& \ms{7.6}{1.4} & \ms{14.0}{1.5}
& \ms{9.8}{1.9} & \ms{16.8}{2.1}
& 9.9 & 17.2 \\

\rowcolormethod
\ourmethod
& \textbf{\ms{14.8}{1.8}} & \textbf{\ms{23.6}{2.5}}
& \textbf{\ms{9.2}{1.5}} & \textbf{\ms{15.6}{1.9}}
& \textbf{\ms{12.4}{1.4}} & \textbf{\ms{19.6}{2.0}}
& \textbf{12.1} & \textbf{19.6} \\

\bottomrule[2\arrayrulewidth]
\end{NiceTabular}%
\end{table}

%% file: sec/5_ablations.tex
\section{Ablations}
\label{sec:ablations}
In this section, we validate \ourmethod's design choices through ablation studies on NSD~\cite{allen2022massive}.
Unless otherwise specified, we train on seven subjects and evaluate on the held-out S1, following the zero-shot protocol defined in~\cref{sec:exp}.

\begin{table}[!b]
    \centering
    \input{tables/brain_enc}
    \vspace{8pt}
    \input{tables/ablations}
\end{table}

\noindent\textbf{Effect of $\imgencoder$, $\brainencoder$, and $\brainencoderfloc$ choice.} 
\Cref{tab:encoders} shows \ourmethod performance as we change the image encoder $\imgencoder$ and the brain encoders $\brainencoder$ and $\brainencoderfloc$. 
We consider encoders of comparable parameter count: fMRI-PTE~\cite{qian2023fmri}, CLIP (ViT-L/14)~\cite{radford2021learning}, and DINOv3 (ViT-L/16)~\cite{simeoni2026dinov}.
We find that image encoders as brain encoders outperform fMRI-PTE, despite the latter being pretrained on fMRI data~\cite{miller2016multimodal}, in accordance with recent findings~\cite{wang2026flatclip, li2026standing}. 
\ourmethod consistently outperforms ZEBRA across all evaluated configurations, with best results when using DINOv3 as both image and brain encoders.

\noindent\textbf{Contribution of the distilled information.}
To assess which information drives the gain of \ourmethod, we keep the distillation scheme fixed and change what the teacher receives in addition to brain responses (Tab.~\ref{tab:privileged}).
In addition to distillation alone, we consider an alternative form of privileged information based on shared stimuli.
For each category $c \in \mathcal{C}$, we replace the subject's fLoc map with their fMRI response to an image representative of $c$, taken from the test images seen by all subjects and excluded from evaluation (details in the \suppmat).
Similar to fLoc maps, these inputs are subject-specific and category-related, but they come from seeing natural images instead of a dedicated localizer experiment. 
Results show that distillation alone already improves over \baseline, suggesting that it acts as a regularizer for cross-subject generalization.
Natural-image responses do not improve on distillation alone, whereas fLoc maps do, indicating that the benefit of distillation depends on the information it transfers.
We attribute this to the fact that category-selective information is more difficult to isolate from individual natural-image responses than from fLoc maps, which explicitly contrast responses across categories.

\noindent\textbf{Distillation strategy.}
We compare \ourmethod with an offline variant, where we first train a single model as described in~\cref{sec:oracle}, and then we use it as a frozen teacher to distill the student.
Tab.~\ref{tab:distillation} shows that offline distillation improves over \baseline, and joint training increases accuracy further, with consistent gains in all metrics.
This suggests that the student benefits from a teacher whose predictions evolve during training, rather than from fixed targets.

\noindent\textbf{Effect of fine-tuning of $\brainencoder$ and $\brainencoder^{*}$.}
We ablate different fine-tuning strategies for the brain encoders, progressively increasing the adaptation capacity.
In every case, $\brainencoder$ and $\brainencoder^{*}$ use the same strategy, and we always train the patch embeddings and the projector head.
We start from a fully frozen ViT backbone, then either unfreeze the LayerNorm parameters of each block or insert LoRA~\cite{hu2022lora} adapters into the QKV projections of the attention layers. 
Finally, we apply full fine-tuning.
Results in Tab.~\ref{tab:finetuning} show that accuracy increases with the amount of adaptation, with full fine-tuning performing best by a large margin.
This suggests that the backbone needs substantial adaptation to the fMRI input, without losing generalization to unseen subjects.

{\renewcommand{\thefootnote}{$\dagger$}%
 \footnotetext{Excluding samples used as privileged information from the test.}}

\begin{wrapfigure}{r}{0.45\linewidth}
    \vspace{-10pt}
    \centering
    \includegraphics[width=\linewidth]{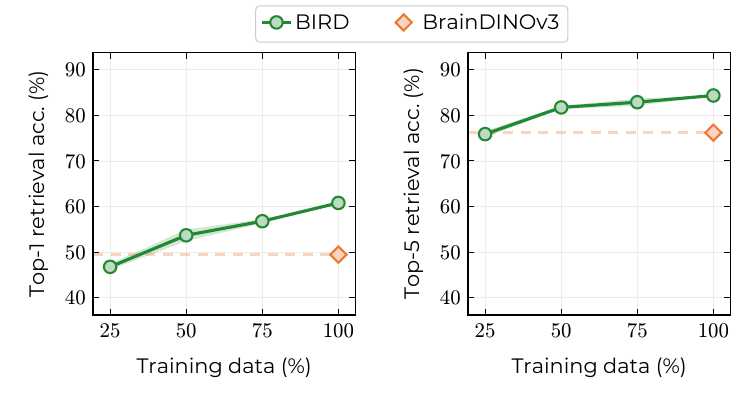}
    \caption{\textbf{Scaling of training set size.} We report brain-to-image Top-1 and Top-5 accuracy (\%) of \hlbox{methodcol}{\ourmethod}~on subject S1 as a function of the training data. Shaded areas show std across seeds. Dashed lines mark \hlbox{baselinecol}{\baseline}~trained on the full set.}
    \label{fig:scaling}
    \vspace{18pt}
    \includegraphics[width=0.8\linewidth]{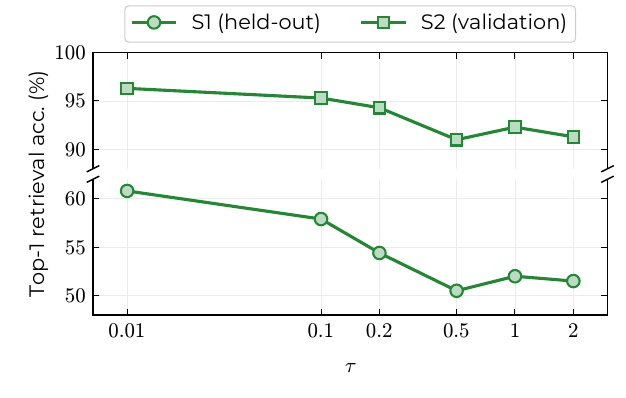}
    \caption{\textbf{Effect of distillation temperature $\tau$.} We tune $\tau$ using data from a training subject (S2) as a validation set.}
    \label{fig:tau}
\end{wrapfigure}

\noindent\textbf{Scaling of training set size.}
We investigate how retrieval performance scales with the amount of training data.
We repeat the zero-shot experiment using $25\%$, $50\%$, and $75\%$ of each training subject's data, running each configuration with three different seeds.
For each seed, we sample nested subsets, ensuring that $25\%$ subset $\subset$ $50\%$ subset $\subset$ $75\%$ subset. 
~\Cref{fig:scaling} shows that the accuracy consistently improves as the amount of training data increases.
Notably, \ourmethod outperforms \baseline, which is trained on the full training set, in Top-1 accuracy using only $50\%$ of the data, while achieving comparable Top-5 results with just $25\%$ of the data.
Results are consistent across seeds.

\noindent\textbf{Effect of distillation temperature $\tau$.}
We tune the temperature $\tau$ of the $D_{\mathrm{KL}}$ loss in~\cref{eq:kd_loss} using data from a training subject (S2) as a validation set, before evaluating on the held-out subject (S1).
We consider $\tau \in \{0.01, 0.1, 0.2, 0.5, 1, 2\}$.
\Cref{fig:tau} reports the Top-1 accuracy on both S2 and S1. 
Accuracy decreases as $\tau$ increases, with $\tau = 0.01$ yielding the best performance on both subjects.
This suggests that the student benefits from sharper teacher distributions, and that the temperature selected on a training subject transfers well to unseen subjects.

%% file: tables/brain_enc.tex
\caption{\textbf{Effect of $\imgencoder$, $\brainencoder$, and $\brainencoderfloc$ choice.} We report brain-to-image Top-1, Top-5 accuracy ($\%$) and mean rank (MR) metrics for subject S1. Metrics are reported as mean $\pm$ std over 30 repetitions on a 300-sample subset of the subject's test set.}
\label{tab:encoders}
\tablesetup

\begin{minipage}{\linewidth}
\begin{NiceTabular}{X[l] X[l] MMM}[width=\linewidth]
\toprule[2\arrayrulewidth]
\multicolumn{2}{c}{Encoders}
& \multicolumn{3}{c}{Subject S1} \\
\cmidrule(lr){1-2}
\cmidrule(lr){3-5}
$\imgencoder$ & $\brainencoder$, $\brainencoder^{*}$
& Top-1 $\uparrow$ & Top-5 $\uparrow$ & MR $\downarrow$ \\
\midrule[2\arrayrulewidth]

\Block[l,fill=gray!10]{1-5}{ZEBRA~\cite{wang2025zebra}} \\
CLIP ViT-BigG/14 & fMRI-PTE UKB
& \ms{16.5}{1.6} & \ms{40.8}{1.8} & \ms{21.4}{1.4} \\

\Block[l,fill=gray!10]{1-5}{\ourmethod} \\
CLIP ViT-L/14 & fMRI-PTE UKB
& \ms{36.8}{2.6} & \ms{65.7}{2.4} & \ms{11.3}{1.1} \\
CLIP ViT-L/14 & CLIP ViT-L/14
& \ms{40.2}{2.6} & \ms{69.0}{2.6} & \ms{9.7}{0.8} \\
DINOv3 ViT-L/16 & fMRI-PTE UKB
& \ms{43.4}{2.1} & \ms{72.7}{1.6} & \ms{8.6}{1.0} \\
\rowcolormethod
DINOv3 ViT-L/16 & DINOv3 ViT-L/16
& \textbf{\ms{60.8}{2.5}} & \textbf{\ms{84.3}{1.6}} & \textbf{\ms{4.8}{0.5}} \\

\bottomrule[2\arrayrulewidth]
\end{NiceTabular}%
\end{minipage}

%% file: tables/ablations.tex
\caption{\textbf{Impact of distillation and fine-tuning strategies.} We ablate the main design choices of our distillation: a) the privileged information used; b) the distillation strategy; and c) the fine-tuning strategy. Metrics are reported as mean $\pm$ std over 30 repetitions on a 300-sample subset of the subject's test set.}
\label{tab:ablations}
\tablesetup

\begin{minipage}{\linewidth}
\begin{NiceTabular}{X[l] MMM}[width=\linewidth]
\toprule[2\arrayrulewidth]
& \multicolumn{3}{c}{Subject S1} \\
\cmidrule(lr){2-4}
Model & Top-1 $\uparrow$ & Top-5 $\uparrow$ & MR $\downarrow$ \\
\midrule[2\arrayrulewidth]

\baseline & \ms{49.5}{2.2} & \ms{76.2}{1.5} & \ms{7.3}{0.6} \\
\midrule

\Block[l,fill=gray!10]{1-4}{\textit{a) Distillation contribution$^{\dagger}$\tablepartlabel{tab:privileged}}} \\
Distillation & \ms{58.1}{1.9} & \ms{83.0}{1.6} & \ms{5.7}{0.7} \\ 
~~+ natural-image responses & \ms{56.9}{2.5} & \ms{81.2}{1.7} & \ms{5.5}{0.5} \\
~~+ fLoc (\ourmethod) & \ms{60.8}{2.5} & \ms{83.8}{1.7} & \ms{5.0}{0.6} \\

\Block[l,fill=gray!10]{1-4}{\textit{b) Distillation strategy \tablepartlabel{tab:distillation}}} \\
Offline distillation & \ms{56.3}{2.6} & \ms{81.0}{1.8} & \ms{5.1}{0.5} \\

\Block[l,fill=gray!10]{1-4}{\textit{c) Fine-tuning strategy \tablepartlabel{tab:finetuning}}} \\
Frozen ViT & \ms{42.6}{2.4} & \ms{72.9}{2.1} & \ms{7.6}{0.8} \\
LayerNorm & \ms{43.4}{3.0} & \ms{75.3}{1.8} & \ms{7.4}{0.8} \\
Attention LoRA & \ms{49.0}{1.7} & \ms{77.1}{2.0} & \ms{6.8}{0.9} \\ \midrule
\rowcolormethod
\ourmethod & \textbf{\ms{60.8}{2.5}} & \textbf{\ms{84.3}{1.6}} & \textbf{\ms{4.8}{0.5}} \\

\bottomrule[2\arrayrulewidth]
\end{NiceTabular}%
\end{minipage}

%% file: sec/6_conclusion.tex
\section{Conclusion}
\label{sec:conclusion}

We addressed zero-shot cross-subject brain-to-image retrieval, in which a model decodes brain activity from novel subjects unseen during training.
We showed that subjects' functional organization substantially improves retrieval on unseen subjects, beyond what anatomical alignment provides.
Building on this, we introduced \ourmethod, a teacher-student knowledge distillation framework that uses functional localizer maps as privileged information available only at training time, achieving state-of-the-art results on NSD.
Moreover, \ourmethod also generalizes to the BOLD5000 dataset, despite variations in scanner, stimuli, and subjects, suggesting that the student learns structures shared across brains rather than properties of a single dataset.
Nevertheless, the performance gap between in-domain and out-of-domain evaluation highlights the challenge of generalizing across datasets.
Future work should explore more diverse acquisition protocols and broader subject populations to further assess the transferability of the learned representations.

%% file: sec/X_suppl.tex
\renewcommand{\thetable}{\Alph{table}}
\renewcommand{\thefigure}{\Alph{figure}}
\renewcommand{\theequation}{\Alph{equation}}

\setcounter{table}{0}\setcounter{figure}{0}
\setcounter{equation}{0}

The appendix supplements the main paper with additional details regarding:
\crefalias{section}{appendix}
\crefalias{subsection}{subappendix}
\begin{itemize}
    \item Implementation details (\Cref{sec:impl_det});
    \item Flatmap construction (\Cref{sec:flatmap});
    \item BOLD5000 split (\Cref{sec:bold_split});
    \item Natural-image selection (\Cref{sec:image_selection});
    \item Additional results (\Cref{sec:add_res}).
\end{itemize}

\section{Implementation details}
\label{sec:impl_det}
\noindent\textbf{Architecture.} We initialize the image encoder $\imgencoder$ and both brain encoders, $\brainencoder$ and $\brainencoderfloc$, from DINOv3 (ViT-L/16), keeping $\imgencoder$ frozen throughout training.
The flatmap $F$ is a single-channel input of size $256 \times 256$, and the fLoc maps $L$ stack five pixel-aligned channels of the same spatial size, one per category.
To process $F$, we replace the RGB patch embedding layer of both brain encoders with a single-channel layer, whose weights are initialized at random.
This yields $256$ patch tokens of dimension $1024$.
The teacher $\brainencoderfloc$ embeds $L$ with an additional 5-channel patch embedding layer, initialized to zero, and adds its output to the patch tokens of $F$ before the transformer blocks.
Finally, each brain encoder ends with a 2-layer MLP projection head to match the $196\times 1024$ dimensionality of the output that $\imgencoder$ produces for $224 \times 224$ images.

\noindent\textbf{Training.} \ourmethod is trained for 50 epochs on four NVIDIA H100 64GB GPUs, with a global batch size of 128.
We use AdamW with a peak learning rate of $1 \times 10^{-4}$ and a weight decay of $0.05$.
The learning rate is warmed up linearly over the first 10\% of training, then decays to zero following a cosine schedule.
Gradients are clipped to a maximum norm of $1.0$.
Training uses bf16 mixed precision and is distributed with HuggingFace $\texttt{accelerate}$ and DeepSpeed ZeRO stage 2.
In the few-shot setting, we fine-tune only the student on the support set of the test subject, using the SoftCLIP loss $\mathcal{L}^{\student}_{\text{SoftCLIP}}$ alone. We keep the same hyperparameters and train for only 5 epochs on a single GPU with batch size of 32.
For the LoRA training ablation~(Tab. \ref{tab:finetuning}), we use rank $r = 16$, $\alpha = 16$, and dropout $0.05$, and we keep all other hyperparameters unchanged.

\noindent\textbf{SoftCLIP loss.} SoftCLIP loss implementation details follow previous work~\cite{scotti2023reconstructing, pmlr-v235-scotti24a}.
Given a batch of image-response pairs, for each image embedding $\mathbf{z}_i$ we define a soft target distribution over the images in the batch from image-image similarities:
\begin{equation}
    \pi_j(\mathbf{z}_i) = \frac{\exp\Bigl( \frac{\langle \mathbf{z}_i, \mathbf{z}_j \rangle}{\tau_{\text{c}}} \Bigr)}{\sum_k \exp\Bigl( \frac{\langle \mathbf{z}_i, \mathbf{z}_k \rangle}{\tau_{\text{c}}}\Bigr)}.
    \label{eq:softclip_target}
\end{equation}
Here, the SoftCLIP temperature $\tau_{\text{c}}$ follows a cosine schedule over the training epochs, going from $\tau_{\text{c}}^{\text{start}}=0.004$ to $\tau_{\text{c}}^{\text{end}}=0.0075$.
For model $\mathcal{M}\in\{\student,\teacher\}$ the predicted brain-to-image and image-to-brain distributions are $p_{j}^{\mathcal{M}}(\hat{\mathbf{z}}_i^{\mathcal{M}})$ and $q_{j}^{\mathcal{M}}(\mathbf{z}_i)$ from \hyperref[eq:similarities]{Equation~(\ref*{eq:similarities})} of the main paper computed with $\tau_{\text{c}}$ instead of $\tau$.
Thus, 
\begin{equation}
    \mathcal{L}^\mathcal{M}_{\text{SoftCLIP}} = -\frac{1}{2}\, \mathbb{E}_i \sum_j \pi_j(\mathbf{z}_i) \Bigl[ \log p^\mathcal{M}_j(\hat{\mathbf{z}}^\mathcal{M}_i) + \log q^\mathcal{M}_j(\mathbf{z}_i) \Bigr],
\end{equation}
where $\mathbb{E}_i$ denotes the average over pairs.

\noindent\textbf{Evaluating ZEBRA for retrieval.} 
ZEBRA~\cite{wang2025zebra} is a zero-shot fMRI-to-image reconstruction method. 
Since no pretrained checkpoint is available, we train ZEBRA with the official code on the same subjects and splits as \ourmethod and we use it as a retrieval baseline, keeping the architecture and adding no retrieval-specific components.
Training consists of two stages: first aligning the fMRI encoder to CLIP image embeddings, then training the diffusion prior on top of the frozen encoder.
Each stage runs for 50 epochs on four NVIDIA A100 64GB GPUs with bf16 mixed precision, with a global batch size of 256 and 128, respectively.
We use the subject-invariant semantic embedding produced by ZEBRA's fMRI encoder as the brain embedding.
We compare it with the embeddings of the candidate images from ZEBRA's image encoder using cosine similarity, following the same protocol as \ourmethod.

\section{Flatmap construction}
\label{sec:flatmap}

We detail how we compute the subject-specific mapping $\phi_n$ of~\cref{sec:ourbaseline}.

\noindent\textbf{NSD and BOLD5000 fMRI responses.} 
We follow the cortical-surface preprocessing of The Pictorial Cortex~\cite{huo2026pictorial}, which builds on the 2D surface representation of fMRI-PTE~\cite{qian2023fmri} and NeuroPictor~\cite{huo2024neuropictor}.
For NSD~\cite{allen2022massive}, we use the single-trial betas estimated with GLMSingle~\cite{prince2022improving}, provided on the fsaverage surface ($163{,}842$ vertices per hemisphere).
We resample them to the common fsLR32k surface ($32{,}492$ vertices per hemisphere) and z-score within each session.
We project the result onto 2D flatmaps of size $1023 \times 2514$ using the $\texttt{pycortex}$ toolbox~\cite{gao2015pycortex}.
Finally, we select only early and higher-level visual ROIs from the HCP-MMP atlas~\cite{glasser2016multi}, resulting in a 1-channel cropped image of dimension $256 \times 256$.
For BOLD5000~\cite{chang2019bold5000}, we use the single-trial betas estimated with the same GLMSingle, as for NSD.
Unlike NSD, these betas are released in each participant's native volume.
Therefore, we first project them onto the fsaverage surface and then follow the same steps as for NSD.

\noindent\textbf{Functional localizer maps.}
NSD provides a continuous t-value map for each category on each subject’s native cortical surface. 
We first transfer these maps to the fsaverage surface with NSD’s nearest-neighbour mapping, and then resample, project and crop them in the same manner as the single-trial betas. 
Unlike the betas, the maps are not z-scored, since each category has a single map and t-values are already on a common scale. 

\section{BOLD5000 split}
\label{sec:bold_split}
We detail here the support/test split of BOLD5000~\cite{chang2019bold5000} used in~\cref{sec:exp}.
BOLD5000 contains 4,916 unique images: 2,000 from COCO~\cite{lin2014microsoft}, 1,916 from ImageNet~\cite{5206848} and 1,000 scene images from SUN~\cite{xiao2010sun}.
Of the COCO images, 982 coincide with the NSD shared images, which form the NSD test set and are excluded from training.
We draw the support set for few-shot evaluation only from the remaining 1,018 COCO images, while the test set contains all the other 3,898 images.
In this way, we ensure no test image is seen during training on NSD or during few-shot adaptation, and all subjects share the same test set.

\section{Natural-image selection}
\label{sec:image_selection}
\begin{figure*}[p]
  \begin{minipage}[c][\textheight][s]{\textwidth}
    \centering
    \vspace*{\fill}
    {\input{tables_supp/prompts}}
    \par\vspace{15mm}
    \captionanchorhere
    \includegraphics[width=\linewidth]{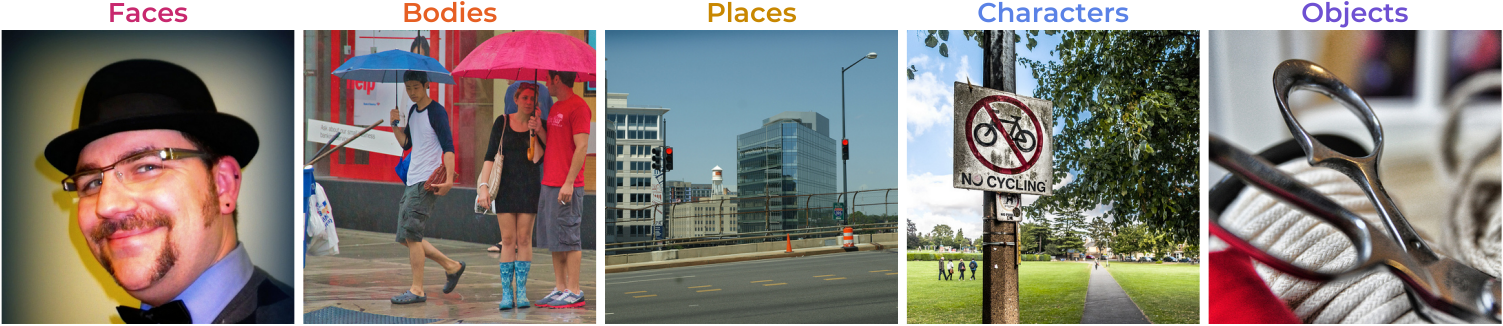}
    \captionof{figure}{\textbf{Natural images for each fLoc category.} We show the shared NSD test image selected for each category $c\in\mathcal{C}$.}
    \label{fig:images_floc}
    \vspace*{\fill}
  \end{minipage}
\end{figure*}

We detail here how we select the representative images used in the ablation of~\cref{sec:ablations} (Tab.~\ref{tab:privileged}).
The candidate pool contains the 872 shared test images seen by all eight subjects, to ensure that each subject contributes their own response to the same selected images.
Since COCO~\cite{lin2014microsoft} does not provide annotations for all the categories in $\mathcal{C}$, we assign images to categories with zero-shot CLIP~\cite{radford2021learning}.
For each category $c\in\mathcal{C}$, we design prompts (\cref{tab:clip_prompts}) describing a typical fLoc stimulus, and average their text embeddings into a single prototype.
We also add an auxiliary animals group: natural images often contain animals, matching none of the fLoc categories, and without this group they would be assigned to the closest one.
We choose the image with the highest image-text cosine similarity.
\Cref{fig:images_floc} shows the selected images.

\section{Additional results}
\label{sec:add_res}
\begin{figure*}[t]
    \centering
    \includegraphics[width=0.97\linewidth]{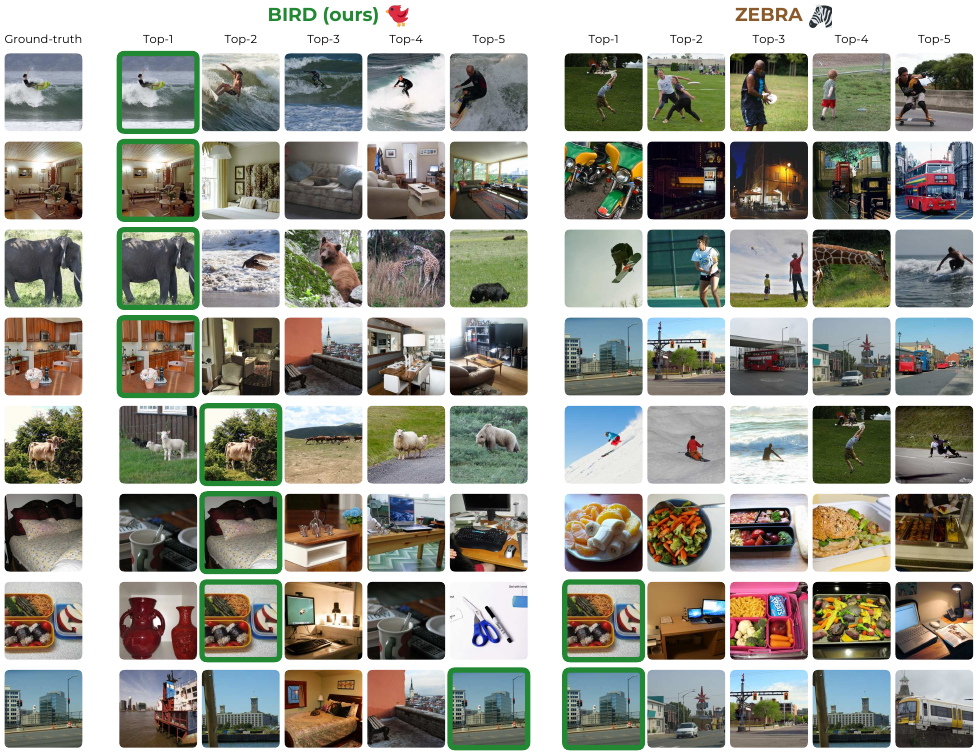}
    \caption{\textbf{Additional zero-shot retrieval examples.} We show the Top-5 images retrieved by \hlbox{methodcol}{\ourmethod} and \hlbox{zebra}{ZEBRA}~\cite{wang2025zebra} on NSD~\cite{allen2022massive} for subject S1, out of 982 test images. Green boxes mark correct retrieval.}
    \label{fig:zs_qual_supp}
\end{figure*}

\begin{figure*}[t]
    \centering
    \includegraphics[width=0.97\linewidth]{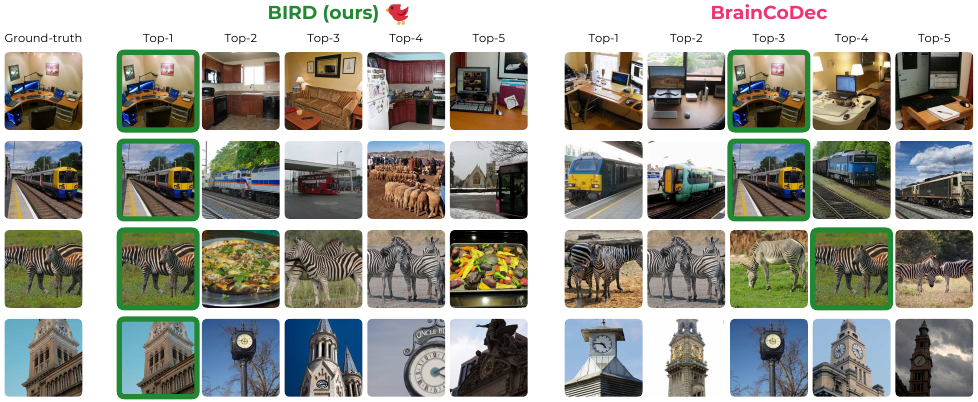}
    \caption{\textbf{Few-shot retrieval examples.} We show the Top-5 images retrieved by \hlbox{methodcol}{\ourmethod} and \hlbox{braincodec}{BrainCoDec}~\cite{nan2026meta} on NSD~\cite{allen2022massive} for subject S1 with $k = 200$, out of 982 test images. Green boxes mark correct retrieval.}
    \label{fig:fs_qual_supp}
\end{figure*}

\Cref{fig:zs_qual_supp,fig:fs_qual_supp} show additional retrieval examples in the zero-shot and few-shot settings. \ourmethod consistently retrieves the correct image with high accuracy, and most of the retrieved images share the same semantic content.
We also report quantitative results on the NSD subjects not included in the main paper and under additional evaluation protocols.
Four NSD subjects (S1, S2, S5 and S7) completed all scan sessions and have 982 test images, while the other four completed fewer sessions and have 894 (S3 and S6) or 872 (S4 and S8) test images.
\Cref{tab:zs_b2i_subset_02} extends the zero-shot brain-to-image evaluation of~\cref{tab:zeroshot} to the remaining four subjects (S3, S4, S6 and S8).
Accuracy is lower for these subjects, but \ourmethod outperforms ZEBRA and \baseline on every subject and metric.
\Cref{tab:zs_i2b_subset} reports image-to-brain retrieval for all eight subjects with the same protocol (300 candidates, 30 repetitions) defined in~\cref{sec:exp} and shows the same trend.
\Cref{tab:zs_b2i_full,tab:zs_i2b_full} repeat the evaluation for both retrieval directions on the full test set, ranking each sample against all of the subject's test images instead of 300 candidates.
This setting is harder as the retrieval pool is enlarged, and accuracy drops for every method, but \ourmethod still outperforms ZEBRA and \baseline on every subject.
\Cref{tab:fs_subset_02} extends the few-shot comparison of~\cref{tab:fewshot} to S3, S4, S6 and S8.
Following BrainCoDec~\cite{nan2026meta}, all methods are trained on the four subjects who completed all sessions, and \ourmethod is adapted with $k = 200$ support samples.
\Cref{tab:fs_support_size} reports the few-shot accuracy of \ourmethod on the four subjects of the main paper (S1, S2, S5 and S7), with the setup of~\cref{tab:fewshot}, as the support set grows from $k = 10$ to $k = 200$.
\Cref{tab:bold5000-zero-fewshot-img2brain} reports image-to-brain retrieval on BOLD5000, complementing the brain-to-image results of~\cref{tab:bold5000-zero-fewshot}.

\clearpage

\newcommand{\tablepage}[1]{%
  \begin{table*}[p]
    \begin{minipage}[c][\textheight][s]{\textwidth}
      \vspace*{\fill}#1\vspace*{\fill}
    \end{minipage}
  \end{table*}}

\tablepage{%
  \input{tables_supp/zs_b2i_subset_02}
  \par\vfill
  \input{tables_supp/zs_i2b_subset}}

\tablepage{%
  \input{tables_supp/zs_b2i_full}
  \par\vfill
  \input{tables_supp/zs_i2b_full}}

\tablepage{%
  \input{tables_supp/fs_subset_02}
  \par\vfill
  \input{tables_supp/support_fs}
  \par\vfill
  \input{tables_supp/bold_supp}}

\clearpage

%% file: tables_supp/prompts.tex
\captionof{table}{\textbf{Prompts for category assignment.} We report prompts used to assign shared NSD test images to fLoc categories.}
\label{tab:clip_prompts}
{\small
\setlength{\tabcolsep}{6pt}
\renewcommand{\arraystretch}{1.15}
\begin{NiceTabular}{@{}l@{\hspace{2cm}}X[l]@{}}[width=\linewidth]
\toprule
Category & Prompts \\
\midrule
\Block[l]{4-1}{\textcolor{grad2}{\textbf{Faces}}}
  & \prompt{a close-up photo of a person's face} \\
  & \prompt{a portrait photo of a human face} \\
  & \prompt{a photo of a smiling face looking at the camera} \\
  & \prompt{a headshot of a person} \\
\midrule
\Block[l]{4-1}{\textcolor{grad1}{\textbf{Bodies}}}
  & \prompt{a photo of a person's whole body} \\
  & \prompt{a photo of people standing, full body visible} \\
  & \prompt{a photo of a person playing a sport} \\
  & \prompt{a photo of human arms, legs and hands} \\
\midrule
\Block[l]{5-1}{\textcolor{grad3}{\textbf{Places}}}
  & \prompt{a photo of a landscape} \\
  & \prompt{a photo of a building exterior} \\
  & \prompt{a photo of an empty room interior} \\
  & \prompt{a photo of a street scene} \\
  & \prompt{a wide view photo of a place} \\
\midrule
\Block[l]{4-1}{\textcolor{grad0}{\textbf{Characters}}}
  & \prompt{a photo of a sign with written text} \\
  & \prompt{a photo of printed words and letters} \\
  & \prompt{a photo of numbers and letters} \\
  & \prompt{a photo of a street sign with text} \\
\midrule
\Block[l]{5-1}{\textcolor{grad4}{\textbf{Objects}}}
  & \prompt{a close-up photo of an object} \\
  & \prompt{a photo of a vehicle} \\
  & \prompt{a photo of food on a plate} \\
  & \prompt{a photo of a household item} \\
  & \prompt{a photo of a tool or a device} \\
\midrule
\Block[l]{3-1}{\textcolor{gray}{\textbf{Animals}}}
  & \prompt{a photo of an animal} \\
  & \prompt{a photo of a pet} \\
  & \prompt{a photo of wild animals} \\
\bottomrule[2\arrayrulewidth]
\end{NiceTabular}\par}

%% file: tables_supp/zs_b2i_subset_02.tex
\centering
\caption{\textbf{Zero-shot brain-to-image retrieval performance on NSD~\cite{allen2022massive}.} We report brain-to-image Top-1, Top-5 accuracy ($\%$) and mean rank (MR) metrics for subjects S3, S4, S6 and S8, which are unseen during training. All methods are trained on seven subjects. Metrics are reported as mean $\pm$ std over 30 repetitions on a 300-sample subset of the subject's test set.}
\label{tab:zs_b2i_subset_02}
\scriptsize
\setlength{\tabcolsep}{3pt}

\fittable{%
\begin{NiceTabular}{l *{12}{c} | *{3}{c}}
\toprule[2\arrayrulewidth]
& \multicolumn{3}{c}{Subject S3}
& \multicolumn{3}{c}{Subject S4}
& \multicolumn{3}{c}{Subject S6}
& \multicolumn{3}{c}{Subject S8}
& \multicolumn{3}{c}{Mean} \\
\cmidrule(lr){2-4}
\cmidrule(lr){5-7}
\cmidrule(lr){8-10}
\cmidrule(lr){11-13}
\cmidrule(lr){14-16}
Model & Top-1 $\uparrow$ & Top-5 $\uparrow$ & MR $\downarrow$
& Top-1 $\uparrow$ & Top-5 $\uparrow$ & MR $\downarrow$
& Top-1 $\uparrow$ & Top-5 $\uparrow$ & MR $\downarrow$
& Top-1 $\uparrow$ & Top-5 $\uparrow$ & MR $\downarrow$
& Top-1 $\uparrow$ & Top-5 $\uparrow$ & MR $\downarrow$ \\
\midrule[2\arrayrulewidth]

ZEBRA~\cite{wang2025zebra} 
& \ms{9.4}{1.2} & \ms{28.1}{2.5} & \ms{36.3}{2.2} 
& \ms{10.4}{1.5} & \ms{30.2}{2.1} & \ms{31.6}{1.8} 
& \ms{4.5}{1.1} & \ms{16.2}{1.5} & \ms{53.1}{2.2} 
& \ms{10.8}{1.4} & \ms{30.2}{1.8} & \ms{34.2}{1.9} 
& 8.8 & 26.2 & 38.8 \\

\baseline
& \ms{29.4}{2.0} & \ms{55.8}{2.3} & \ms{15.5}{1.4} 
& \ms{32.7}{1.9} & \ms{60.9}{2.5} & \ms{14.5}{1.6} 
& \ms{15.2}{2.0} & \ms{38.0}{2.4} & \ms{31.3}{2.4} 
& \ms{26.2}{2.0} & \ms{51.1}{2.4} & \ms{22.4}{1.8} 
& 25.9 & 51.4 & 20.9 \\

\rowcolormethod
\ourmethod
 & \textbf{\ms{33.3}{2.2}} & \textbf{\ms{61.6}{2.2}} & \textbf{\ms{12.6}{1.1}} 
 & \textbf{\ms{39.8}{1.9}} & \textbf{\ms{69.6}{1.8}} & \textbf{\ms{11.6}{1.6}} 
 & \textbf{\ms{19.1}{2.3}} & \textbf{\ms{40.5}{2.2}} & \textbf{\ms{29.3}{2.2}} 
 & \textbf{\ms{30.6}{2.1}} & \textbf{\ms{55.6}{2.6}} & \textbf{\ms{18.2}{1.2} }
 & \textbf{30.7} & \textbf{56.8} & \textbf{17.9} \\

\bottomrule[2\arrayrulewidth]
\end{NiceTabular}%
}

%% file: tables_supp/zs_i2b_subset.tex
\centering
\caption{\textbf{Zero-shot image-to-brain retrieval performance on NSD~\cite{allen2022massive}.} We report image-to-brain Top-1, Top-5 accuracy ($\%$) and mean rank (MR) metrics for all eight subjects, each unseen during training. All methods are trained on the remaining seven subjects. Metrics are reported as mean $\pm$ std over 30 repetitions on a 300-sample subset of the subject's test set.}
\label{tab:zs_i2b_subset}
\scriptsize
\setlength{\tabcolsep}{3pt}

\fittable{%
\begin{NiceTabular}{l *{12}{c} | *{3}{c}}
\toprule[2\arrayrulewidth]
& \multicolumn{3}{c}{Subject S1}
& \multicolumn{3}{c}{Subject S2}
& \multicolumn{3}{c}{Subject S5}
& \multicolumn{3}{c}{Subject S7}
& \multicolumn{3}{c}{Mean} \\
\cmidrule(lr){2-4}
\cmidrule(lr){5-7}
\cmidrule(lr){8-10}
\cmidrule(lr){11-13}
\cmidrule(lr){14-16}
Model & Top-1 $\uparrow$ & Top-5 $\uparrow$ & MR $\downarrow$
& Top-1 $\uparrow$ & Top-5 $\uparrow$ & MR $\downarrow$
& Top-1 $\uparrow$ & Top-5 $\uparrow$ & MR $\downarrow$
& Top-1 $\uparrow$ & Top-5 $\uparrow$ & MR $\downarrow$
& Top-1 $\uparrow$ & Top-5 $\uparrow$ & MR $\downarrow$ \\
\midrule[2\arrayrulewidth]

ZEBRA~\cite{wang2025zebra} 
& \ms{17.0}{1.8} & \ms{42.0}{2.3} & \ms{20.3}{1.2} 
& \ms{16.8}{1.8} & \ms{42.1}{1.6} & \ms{20.2}{1.6} 
& \ms{12.2}{2.0} & \ms{35.1}{1.9} & \ms{23.7}{1.6} 
& \ms{10.5}{1.5} & \ms{27.6}{2.3} & \ms{39.4}{2.6} 
& 14.1 & 36.7 & 25.9 \\

\baseline
& \ms{51.7}{1.9} & \ms{78.0}{1.6} & \ms{7.0}{0.8} 
& \ms{56.0}{3.1} & \ms{84.4}{2.0} & \ms{4.5}{0.4} 
& \ms{35.2}{1.6} & \ms{64.7}{1.8} & \ms{10.8}{1.1} 
& \ms{26.2}{2.1} & \ms{51.3}{2.5} & \ms{21.8}{1.9} 
& 42.3 & 69.6 & 11.0 \\

\rowcolormethod
\ourmethod
& \textbf{\ms{64.7}{2.1}} & \textbf{\ms{86.5}{1.6}} & \textbf{\ms{4.3}{0.5}} 
& \textbf{\ms{70.0}{2.3}} & \textbf{\ms{90.9}{1.3}} & \textbf{\ms{2.8}{0.3}} 
& \textbf{\ms{42.6}{2.1}} & \textbf{\ms{72.5}{2.2}} & \textbf{\ms{8.3}{1.2}} 
& \textbf{\ms{30.2}{1.9}} & \textbf{\ms{57.1}{2.0}} & \textbf{\ms{17.3}{1.6}} 
& \textbf{51.9} & \textbf{76.8} & \textbf{8.2} \\
\midrule[2\arrayrulewidth]

\addlinespace[8pt]
& \multicolumn{3}{c}{Subject S3}
& \multicolumn{3}{c}{Subject S4}
& \multicolumn{3}{c}{Subject S6}
& \multicolumn{3}{c}{Subject S8}
& \multicolumn{3}{c}{Mean} \\
\cmidrule(lr){2-4}
\cmidrule(lr){5-7}
\cmidrule(lr){8-10}
\cmidrule(lr){11-13}
\cmidrule(lr){14-16}
Model & Top-1 $\uparrow$ & Top-5 $\uparrow$ & MR $\downarrow$
& Top-1 $\uparrow$ & Top-5 $\uparrow$ & MR $\downarrow$
& Top-1 $\uparrow$ & Top-5 $\uparrow$ & MR $\downarrow$
& Top-1 $\uparrow$ & Top-5 $\uparrow$ & MR $\downarrow$
& Top-1 $\uparrow$ & Top-5 $\uparrow$ & MR $\downarrow$ \\
\midrule[2\arrayrulewidth]

ZEBRA~\cite{wang2025zebra} 
& \ms{11.6}{1.4} & \ms{31.0}{2.2} & \ms{32.7}{2.3} 
& \ms{13.2}{1.4} & \ms{33.1}{1.8} & \ms{30.2}{1.9} 
& \ms{5.1}{1.1} & \ms{16.8}{1.4} & \ms{52.1}{2.4} 
& \ms{12.0}{1.8} & \ms{31.8}{2.2} & \ms{32.4}{2.0} 
& 10.5 & 28.2 & 36.8 \\

\baseline
& \ms{30.3}{2.1} & \ms{58.8}{2.3} & \ms{14.7}{1.4} 
& \ms{33.7}{2.2} & \ms{62.6}{2.3} & \ms{13.7}{1.6}
& \ms{16.7}{1.8} & \ms{39.7}{2.8} & \ms{29.5}{2.3} 
& \ms{28.1}{1.9} & \ms{51.0}{2.1} & \ms{21.9}{1.8} 
& 27.2 & 53.0 & 20.0 \\

\rowcolormethod
\ourmethod
& \textbf{\ms{37.3}{2.1}} & \textbf{\ms{67.4}{2.2}} & \textbf{\ms{11.2}{1.0}} 
& \textbf{\ms{42.4}{2.4}} & \textbf{\ms{72.4}{2.0}} & \textbf{\ms{9.7}{1.3}} 
& \textbf{\ms{20.5}{2.1}} & \textbf{\ms{43.4}{2.9}} & \textbf{\ms{26.5}{2.1}} 
& \textbf{\ms{32.7}{2.0}} & \textbf{\ms{59.4}{2.0}} & \textbf{\ms{16.4}{1.3}} 
& \textbf{33.2} & \textbf{60.7} & \textbf{16.0} \\

\bottomrule[2\arrayrulewidth]
\end{NiceTabular}%
}

%% file: tables_supp/zs_b2i_full.tex
\centering
\caption{\textbf{Zero-shot brain-to-image retrieval performance on NSD~\cite{allen2022massive}.} We report brain-to-image Top-1, Top-5 accuracy ($\%$) and mean rank (MR) metrics for all eight subjects, each unseen during training. All methods are trained on seven subjects. Metrics are evaluated on the subject's full test set.}
\label{tab:zs_b2i_full}
\scriptsize
\setlength{\tabcolsep}{3pt}

\fullfittable{16}{%
\begin{NiceTabular}{l *{12}{c} | *{3}{c}}
\toprule[2\arrayrulewidth]
& \multicolumn{3}{c}{Subject S1}
& \multicolumn{3}{c}{Subject S2}
& \multicolumn{3}{c}{Subject S5}
& \multicolumn{3}{c}{Subject S7}
& \multicolumn{3}{c}{Mean} \\
\cmidrule(lr){2-4}
\cmidrule(lr){5-7}
\cmidrule(lr){8-10}
\cmidrule(lr){11-13}
\cmidrule(lr){14-16}
Model & Top-1 $\uparrow$ & Top-5 $\uparrow$ & MR $\downarrow$
& Top-1 $\uparrow$ & Top-5 $\uparrow$ & MR $\downarrow$
& Top-1 $\uparrow$ & Top-5 $\uparrow$ & MR $\downarrow$
& Top-1 $\uparrow$ & Top-5 $\uparrow$ & MR $\downarrow$
& Top-1 $\uparrow$ & Top-5 $\uparrow$ & MR $\downarrow$ \\
\midrule[2\arrayrulewidth]

ZEBRA~\cite{wang2025zebra} 
& 7.7 & 23.6 & 67.9 
& 6.3 & 19.0 & 74.6 
& 5.1 & 17.2 & 84.2 
& 3.2 & 12.5 & 130.0 
& 5.6 & 18.1 & 89.2 \\

\baseline
& 33.8 & 60.7 & 21.3 
& 37.0 & 64.9 & 16.0 
& 18.8 & 42.5 & 38.5 
& 14.0 & 32.2 & 74.2 
& 25.9 & 50.1 & 37.5 \\

\rowcolormethod
\ourmethod
 & \textbf{45.2} & \textbf{72.6} & \textbf{13.8} 
 & \textbf{48.2} & \textbf{74.5} & \textbf{10.7} 
 & \textbf{24.5} & \textbf{50.0} & \textbf{28.2} 
 & \textbf{17.5} & \textbf{34.8} & \textbf{61.7} 
 & \textbf{33.9} & \textbf{58.0} & \textbf{28.6} \\
\midrule[2\arrayrulewidth]
 
\addlinespace[8pt]
& \multicolumn{3}{c}{Subject S3}
& \multicolumn{3}{c}{Subject S4}
& \multicolumn{3}{c}{Subject S6}
& \multicolumn{3}{c}{Subject S8}
& \multicolumn{3}{c}{Mean} \\
\cmidrule(lr){2-4}
\cmidrule(lr){5-7}
\cmidrule(lr){8-10}
\cmidrule(lr){11-13}
\cmidrule(lr){14-16}
Model & Top-1 $\uparrow$ & Top-5 $\uparrow$ & MR $\downarrow$
& Top-1 $\uparrow$ & Top-5 $\uparrow$ & MR $\downarrow$
& Top-1 $\uparrow$ & Top-5 $\uparrow$ & MR $\downarrow$
& Top-1 $\uparrow$ & Top-5 $\uparrow$ & MR $\downarrow$
& Top-1 $\uparrow$ & Top-5 $\uparrow$ & MR $\downarrow$ \\
\midrule[2\arrayrulewidth]

ZEBRA~\cite{wang2025zebra} 
 & 5.1 & 14.0 & 108.3 
 & 4.9 & 15.6 & 88.3 
 & 1.6 & 6.8 & 156.3 
 & 5.0 & 17.4 & 98.8 
 & 4.2 & 13.5 & 112.9 \\

\baseline
 & 18.9 & 39.9 & 44.6
 & 21.4 & 46.3 & 39.1 
 & 7.8 & 22.9 & 91.0 
 & 17.3 & 35.0 & 62.3 
 & 16.4 & 36.0 & 59.2 \\

\rowcolormethod
\ourmethod
& \textbf{22.1} & \textbf{44.3} & \textbf{36.5} 
& \textbf{28.0} & \textbf{52.9} & \textbf{30.0} 
& \textbf{10.3} & \textbf{27.3} & \textbf{85.4} 
& \textbf{20.5} & \textbf{41.7} & \textbf{50.8}
& \textbf{20.2} & \textbf{41.5} & \textbf{50.6} \\

\bottomrule[2\arrayrulewidth]
\end{NiceTabular}}

%% file: tables_supp/zs_i2b_full.tex
\centering
\caption{\textbf{Zero-shot image-to-brain retrieval performance on NSD~\cite{allen2022massive}.} We report image-to-brain Top-1, Top-5 accuracy ($\%$) and mean rank (MR) metrics for all eight subjects, each unseen during training. All methods are trained on seven subjects. Metrics are evaluated on the subject's full test set.}
\label{tab:zs_i2b_full}
\scriptsize
\setlength{\tabcolsep}{3pt}

\fullfittable{16}{%
\begin{NiceTabular}{l *{12}{c} | *{3}{c}}
\toprule[2\arrayrulewidth]
& \multicolumn{3}{c}{Subject S1}
& \multicolumn{3}{c}{Subject S2}
& \multicolumn{3}{c}{Subject S5}
& \multicolumn{3}{c}{Subject S7}
& \multicolumn{3}{c}{Mean} \\
\cmidrule(lr){2-4}
\cmidrule(lr){5-7}
\cmidrule(lr){8-10}
\cmidrule(lr){11-13}
\cmidrule(lr){14-16}
Model & Top-1 $\uparrow$ & Top-5 $\uparrow$ & MR $\downarrow$
& Top-1 $\uparrow$ & Top-5 $\uparrow$ & MR $\downarrow$
& Top-1 $\uparrow$ & Top-5 $\uparrow$ & MR $\downarrow$
& Top-1 $\uparrow$ & Top-5 $\uparrow$ & MR $\downarrow$
& Top-1 $\uparrow$ & Top-5 $\uparrow$ & MR $\downarrow$ \\
\midrule[2\arrayrulewidth]

ZEBRA~\cite{wang2025zebra}
& 7.8 & 24.7 & 65.2
& 9.5 & 22.5 & 63.6
& 5.4 & 18.3 & 77.1
& 4.2 & 14.0 & 129.0
& 6.7 & 19.9 & 83.7 \\

\baseline
& 37.4 & 62.0 & 20.2
& 40.2 & 68.9 & 12.7
& 21.2 & 45.5 & 33.6
& 15.0 & 35.1 & 68.8
& 28.4 & 52.9 & 33.8 \\

\rowcolormethod
\ourmethod
& \textbf{49.8} & \textbf{75.1} & \textbf{12.2}
& \textbf{55.1} & \textbf{81.1} & \textbf{7.2}
& \textbf{28.0} & \textbf{53.7} & \textbf{24.6}
& \textbf{19.3} & \textbf{40.3} & \textbf{55.2}
& \textbf{38.1} & \textbf{62.5} & \textbf{24.8} \\
\midrule[2\arrayrulewidth]

\addlinespace[8pt]
& \multicolumn{3}{c}{Subject S3}
& \multicolumn{3}{c}{Subject S4}
& \multicolumn{3}{c}{Subject S6}
& \multicolumn{3}{c}{Subject S8}
& \multicolumn{3}{c}{Mean} \\
\cmidrule(lr){2-4}
\cmidrule(lr){5-7}
\cmidrule(lr){8-10}
\cmidrule(lr){11-13}
\cmidrule(lr){14-16}
Model & Top-1 $\uparrow$ & Top-5 $\uparrow$ & MR $\downarrow$
& Top-1 $\uparrow$ & Top-5 $\uparrow$ & MR $\downarrow$
& Top-1 $\uparrow$ & Top-5 $\uparrow$ & MR $\downarrow$
& Top-1 $\uparrow$ & Top-5 $\uparrow$ & MR $\downarrow$
& Top-1 $\uparrow$ & Top-5 $\uparrow$ & MR $\downarrow$ \\
\midrule[2\arrayrulewidth]

ZEBRA~\cite{wang2025zebra}
& 5.5 & 16.7 & 96.0
& 7.9 & 19.5 & 84.9
& 2.0 & 7.6 & 154.2
& 6.2 & 17.7 & 93.2
& 5.4 & 15.4 & 107.1 \\

\baseline
& 19.0 & 42.1 & 42.0
& 22.7 & 47.4 & 37.0
& 8.6 & 24.2 & 86.4
& 18.9 & 38.0 & 61.1
& 17.3 & 37.9 & 56.6 \\

\rowcolormethod
\ourmethod
& \textbf{24.8} & \textbf{49.8} & \textbf{32.2}
& \textbf{31.1} & \textbf{56.1} & \textbf{25.2}
& \textbf{11.2} & \textbf{28.2} & \textbf{77.4}
& \textbf{22.2} & \textbf{43.2} & \textbf{45.9}
& \textbf{22.3} & \textbf{44.3} & \textbf{45.2} \\

\bottomrule[2\arrayrulewidth]
\end{NiceTabular}%
}

%% file: tables_supp/fs_subset_02.tex
\centering
\caption{\textbf{Few-shot brain-to-image retrieval performance on NSD~\cite{allen2022massive}.} We report brain-to-image Top-1, Top-5 accuracy ($\%$) and mean rank (MR) metrics for subjects S3, S4, S6 and S8. Following BrainCoDec~\cite{nan2026meta}, methods are trained on the four subjects who completed all sessions and tested on the remaining four. Metrics are reported as mean $\pm$ std over 30 repetitions on a 300-sample subset of the subject's test set.}
\label{tab:fs_subset_02}
\scriptsize
\setlength{\tabcolsep}{3pt}

\fittable{%
\begin{NiceTabular}{l *{12}{c} | *{3}{c}}
\toprule[2\arrayrulewidth]
& \multicolumn{3}{c}{Subject S3}
& \multicolumn{3}{c}{Subject S4}
& \multicolumn{3}{c}{Subject S6}
& \multicolumn{3}{c}{Subject S8}
& \multicolumn{3}{c}{Mean} \\
\cmidrule(lr){2-4}
\cmidrule(lr){5-7}
\cmidrule(lr){8-10}
\cmidrule(lr){11-13}
\cmidrule(lr){14-16}
Model & Top-1 $\uparrow$ & Top-5 $\uparrow$ & MR $\downarrow$
& Top-1 $\uparrow$ & Top-5 $\uparrow$ & MR $\downarrow$
& Top-1 $\uparrow$ & Top-5 $\uparrow$ & MR $\downarrow$
& Top-1 $\uparrow$ & Top-5 $\uparrow$ & MR $\downarrow$
& Top-1 $\uparrow$ & Top-5 $\uparrow$ & MR $\downarrow$ \\
\midrule[2\arrayrulewidth]

MindEye2~\cite{pmlr-v235-scotti24a}
& \ms{3.5}{1.1} & \ms{10.3}{3.3} & \ms{25.4}{2.6}
& \ms{3.2}{1.2} & \ms{10.0}{3.5} & \ms{25.7}{2.9}
& \ms{2.7}{1.4} & \ms{8.0}{3.2} & \ms{25.8}{2.9}
& \ms{2.3}{1.9} & \ms{5.0}{2.5} & \ms{25.4}{2.4}
& 2.9 & 8.3 & 25.6 \\

TGBD~\cite{kong2025toward}
& \ms{0.7}{0.1} & \ms{2.7}{0.9} & \ms{49.6}{3.2}
& \ms{0.8}{0.2} & \ms{3.0}{1.0} & \ms{48.4}{3.2}
& \ms{0.6}{0.1} & \ms{2.4}{0.9} & \ms{48.3}{2.8}
& \ms{0.2}{0.1} & \ms{0.4}{0.7} & \ms{50.6}{2.1}
& 0.6 & 2.1 & 49.2 \\

BrainCoDec~\cite{nan2026meta}
& \ms{19.0}{1.9} & \ms{48.3}{2.3} & \textbf{\ms{5.0}{0.3}}
& \ms{16.1}{1.8} & \ms{42.3}{3.0} & \textbf{\ms{6.0}{0.3}}
& \ms{20.1}{2.5} & \ms{48.7}{3.0} & \textbf{\ms{4.5}{0.3}}
& \ms{14.4}{1.6} & \ms{53.3}{4.0} & \textbf{\ms{3.0}{0.3}}
& 17.4 & 48.2 & \textbf{4.6} \\

\baseline
& \ms{50.4}{2.4} & \ms{78.0}{1.7} & \ms{6.9}{0.7} 
& \ms{48.9}{2.3} & \ms{77.8}{1.9} & \ms{6.7}{0.8} 
& \ms{30.9}{2.8} & \ms{58.7}{2.4} & \ms{13.9}{1.2} 
& \ms{37.0}{2.5} & \ms{67.2}{2.2} & \ms{11.7}{1.4} 
& 41.8 & 70.4 & 9.8 \\

\rowcolormethod
\ourmethod
 & \textbf{\ms{55.4}{2.9}} & \textbf{\ms{82.5}{1.6}} & \ms{5.9}{0.8} 
 & \textbf{\ms{51.2}{2.5}} & \textbf{\ms{78.6}{1.9}} & \textbf{\ms{6.0}{0.6}} 
 & \textbf{\ms{36.6}{2.8}} & \textbf{\ms{65.5}{2.6}} & \ms{11.2}{1.0}
 & \textbf{\ms{41.1}{2.2}} & \textbf{\ms{71.5}{1.7}} & \ms{10.8}{1.2}
 & \textbf{46.1} & \textbf{74.5} & 8.4 \\

\bottomrule[2\arrayrulewidth]
\end{NiceTabular}%
}

%% file: tables_supp/support_fs.tex
\centering
\caption{\textbf{Effect of support set size $k$ on few-shot brain-to-image retrieval on NSD~\cite{allen2022massive}.} We report brain-to-image Top-1, Top-5 accuracy ($\%$) and mean rank (MR) metrics of \ourmethod for S1, S2, S5, and S7 as a function of $k$. Metrics are reported as mean $\pm$ std over 30 repetitions on a 300-sample subset of the subject's test set.}
\label{tab:fs_support_size}
\scriptsize
\setlength{\tabcolsep}{3pt}

\fittable{%
\begin{NiceTabular}{l *{12}{c} | *{3}{c}}
\toprule[2\arrayrulewidth]
& \multicolumn{3}{c}{Subject S1}
& \multicolumn{3}{c}{Subject S2}
& \multicolumn{3}{c}{Subject S5}
& \multicolumn{3}{c}{Subject S7}
& \multicolumn{3}{c}{Mean} \\
\cmidrule(lr){2-4}
\cmidrule(lr){5-7}
\cmidrule(lr){8-10}
\cmidrule(lr){11-13}
\cmidrule(lr){14-16}
Support size & Top-1 $\uparrow$ & Top-5 $\uparrow$ & MR $\downarrow$
& Top-1 $\uparrow$ & Top-5 $\uparrow$ & MR $\downarrow$
& Top-1 $\uparrow$ & Top-5 $\uparrow$ & MR $\downarrow$
& Top-1 $\uparrow$ & Top-5 $\uparrow$ & MR $\downarrow$
& Top-1 $\uparrow$ & Top-5 $\uparrow$ & MR $\downarrow$ \\
\midrule[2\arrayrulewidth]

$k=10$
& \ms{38.3}{2.4} & \ms{66.5}{2.4} & \ms{9.8}{0.7}
& \ms{46.0}{2.3} & \ms{76.2}{2.1} & \ms{6.5}{0.6}
& \ms{20.6}{2.2} & \ms{44.9}{2.1} & \ms{21.6}{1.6}
& \ms{18.8}{1.8} & \ms{42.9}{2.0} & \ms{27.4}{2.2}
& 30.9 & 57.6 & 16.3 \\

$k=25$
& \ms{42.6}{2.6} & \ms{72.0}{2.2} & \ms{7.8}{0.6}
& \ms{47.9}{2.1} & \ms{76.4}{1.7} & \ms{6.5}{0.6}
& \ms{23.0}{2.0} & \ms{49.0}{1.9} & \ms{19.6}{1.7}
& \ms{21.0}{1.9} & \ms{46.0}{2.3} & \ms{24.0}{1.9}
& 33.6 & 60.9 & 14.5 \\

$k=50$
& \ms{49.2}{2.3} & \ms{78.6}{1.8} & \ms{5.8}{0.5}
& \ms{49.9}{2.0} & \ms{79.5}{1.9} & \ms{5.2}{0.5}
& \ms{26.7}{2.2} & \ms{55.4}{2.2} & \ms{16.0}{1.6}
& \ms{26.1}{2.1} & \ms{53.5}{1.8} & \ms{18.5}{1.7}
& 38.0 & 66.7 & 11.4 \\

$k=100$
& \ms{56.0}{2.4} & \ms{83.6}{1.5} & \ms{4.6}{0.4}
& \ms{56.5}{2.4} & \ms{85.4}{1.7} & \ms{3.9}{0.5}
& \ms{33.9}{1.9} & \ms{64.2}{1.8} & \ms{11.3}{1.3}
& \ms{33.2}{1.7} & \ms{62.4}{2.3} & \ms{13.5}{1.3}
& 44.9 & 73.9 & 8.3 \\

$k=200$
& \ms{63.7}{2.0} & \ms{88.3}{1.3} & \ms{3.4}{0.4}
& \ms{62.8}{2.8} & \ms{89.8}{1.8} & \ms{2.9}{0.3}
& \ms{40.9}{2.0} & \ms{70.5}{1.9} & \ms{8.4}{1.0}
& \ms{39.3}{2.9} & \ms{69.0}{2.0} & \ms{10.3}{1.1}
& 51.7 & 79.4 & 6.2 \\
\bottomrule[2\arrayrulewidth]
\end{NiceTabular}%
}

%% file: tables_supp/bold_supp.tex
\centering
\caption{\textbf{Zero- and few-shot image-to-brain retrieval performance on BOLD5000~\cite{chang2019bold5000}.} We report image-to-brain Top-5 and Top-10 accuracy ($\%$) for subjects CSI1, CSI2, and CSI3. All models are trained on seven NSD~\cite{allen2022massive} subjects. Metrics are reported as mean $\pm$ std over 30 repetitions on a 300-sample subset of the subject's test set. }
\label{tab:bold5000-zero-fewshot-img2brain}
\scriptsize
\setlength{\tabcolsep}{3pt}

\begin{NiceTabular}{X[l] *{6}{c} | *{2}{c}}[width=\linewidth]
\toprule[2\arrayrulewidth]
& \multicolumn{2}{c}{Subject CSI1}
& \multicolumn{2}{c}{Subject CSI2}
& \multicolumn{2}{c}{Subject CSI3}
& \multicolumn{2}{c}{Mean} \\
\cmidrule(lr){2-3}
\cmidrule(lr){4-5}
\cmidrule(lr){6-7}
\cmidrule(lr){8-9}
Model & Top-5 $\uparrow$ & Top-10 $\uparrow$
& Top-5 $\uparrow$ & Top-10 $\uparrow$
& Top-5 $\uparrow$ & Top-10 $\uparrow$
& Top-5 $\uparrow$ & Top-10 $\uparrow$ \\
\midrule[2\arrayrulewidth]

\rowcolor{gray!10}
\textit{Zero-shot} &&&&&&&& \\
ZEBRA~\cite{wang2025zebra}
& \ms{5.4}{1.4} & \ms{10.4}{1.8}
& \ms{4.3}{0.9} & \ms{8.0}{1.1}
& \ms{5.9}{1.3} & \ms{10.9}{1.5}
& 5.2 & 9.7 \\

\baseline
& \ms{9.1}{1.6} & \ms{15.0}{1.9}
& \ms{5.7}{1.2} & \ms{10.3}{1.5}
& \ms{8.2}{1.7} & \ms{14.0}{1.9}
& 7.7 & 13.1 \\

\rowcolormethod
\ourmethod
& \textbf{\ms{9.7}{1.4}} & \textbf{\ms{15.6}{1.7}}
& \textbf{\ms{6.1}{1.2}} & \textbf{\ms{10.7}{1.3}}
& \textbf{\ms{9.7}{1.7}} & \textbf{\ms{16.3}{2.0}}
& \textbf{8.5} & \textbf{14.2} \\

\rowcolor{gray!10}
\textit{Few-shot} &&&&&&&& \\
\baseline
& \ms{13.5}{2.2} & \ms{21.7}{2.3}
& \ms{9.0}{1.5} & \ms{15.2}{1.5}
& \ms{10.8}{1.8} & \ms{18.6}{2.5}
& 11.1 & 18.5 \\

\rowcolormethod
\ourmethod
& \textbf{\ms{16.1}{1.9}} & \textbf{\ms{26.0}{2.4}}
& \textbf{\ms{9.8}{1.3}} & \textbf{\ms{16.9}{1.9}}
& \textbf{\ms{13.4}{2.0}} & \textbf{\ms{21.4}{2.0}}
& \textbf{13.1} & \textbf{21.4} \\

\bottomrule[2\arrayrulewidth]
\end{NiceTabular}